\documentclass[10pt,twocolumn,letterpaper]{article}

\usepackage[pagenumbers]{cvpr}      
\usepackage{float}
\usepackage{placeins}
\usepackage{multirow}

\definecolor{cvprblue}{rgb}{0.21,0.49,0.74}
\usepackage[pagebackref,breaklinks,colorlinks,allcolors=cvprblue]{hyperref}

\def\confName{CVPR}
\def\confYear{2027}

\title{Learning Semi-Local Equivariant Differential Operators for Planar Curves}

\author{
{\large Fatimah-Alzahraa Fahoum \qquad Ron Kimmel}\\[2pt]
{\normalsize Technion -- Israel Institute of Technology}
}

\begin{document}
\maketitle
\begin{abstract}
Invariant differentiation is fundamental to the construction of geometric differential invariants, yet its numerical approximation from sampled curves is sensitive to nonuniform sampling and coordinate perturbations. We introduce a self-supervised framework for learning semi-local differential operators directly from point samples of planar curves. Rather than prescribing a fixed numerical differentiation stencil or learning individual geometric invariants, a neural network predicts data-dependent coefficients defining a discrete operator. Training penalizes deviations of its action on curve coordinates from the prescribed group-equivariant transformation law and inconsistencies across independently sampled observations, without analytical derivative supervision or knowledge of the underlying curve parameterization. We then demonstrate that the resulting operators approximate differentiation with respect to group-specific invariant arc length, up to a global scale.

We consider the Euclidean, similarity, and equi-affine transformation groups, evaluating differential accuracy against analytical references, equivariance, sampling consistency, and stability under coordinate noise. Beyond their action on curve coordinates, the learned operators can be applied to previously unseen scalar fields. Successive application of the same first-order operator approximates higher-order derivatives without training separate predictors. We further demonstrate their use in zero-shot partial-contour matching and reference-based completion on MPEG-7, using equi-affine differential signatures under unknown transformations and independent resampling. These results advance self-supervised geometric learning beyond the estimation of individual differential quantities toward reusable operators for higher-order geometric computation and shape analysis.
\end{abstract}

\section{Introduction}
\label{sec:intro}

Geometric shape analysis seeks representations that respect the transformations under which shapes are regarded as equivalent. For planar curves, classical differential geometry provides such descriptions through differential invariants and their associated signature curves, which characterize curves up to the action of a prescribed transformation group under suitable regularity and nondegeneracy assumptions~\cite{Olver1995,olver1999classical,calabi1998differential}. Central to their construction is differentiation with respect to the group-specific invariant arc-length parameter associated with the chosen geometry. This operator provides a fundamental mechanism for generating higher-order differential invariants and constructing geometric shape signatures. Consequently, its numerical realization matters beyond the estimation of individual differential quantities, as it provides a common operator for geometric computation.

\begin{figure}[t]
    \centering
    \includegraphics[width=\columnwidth]
        {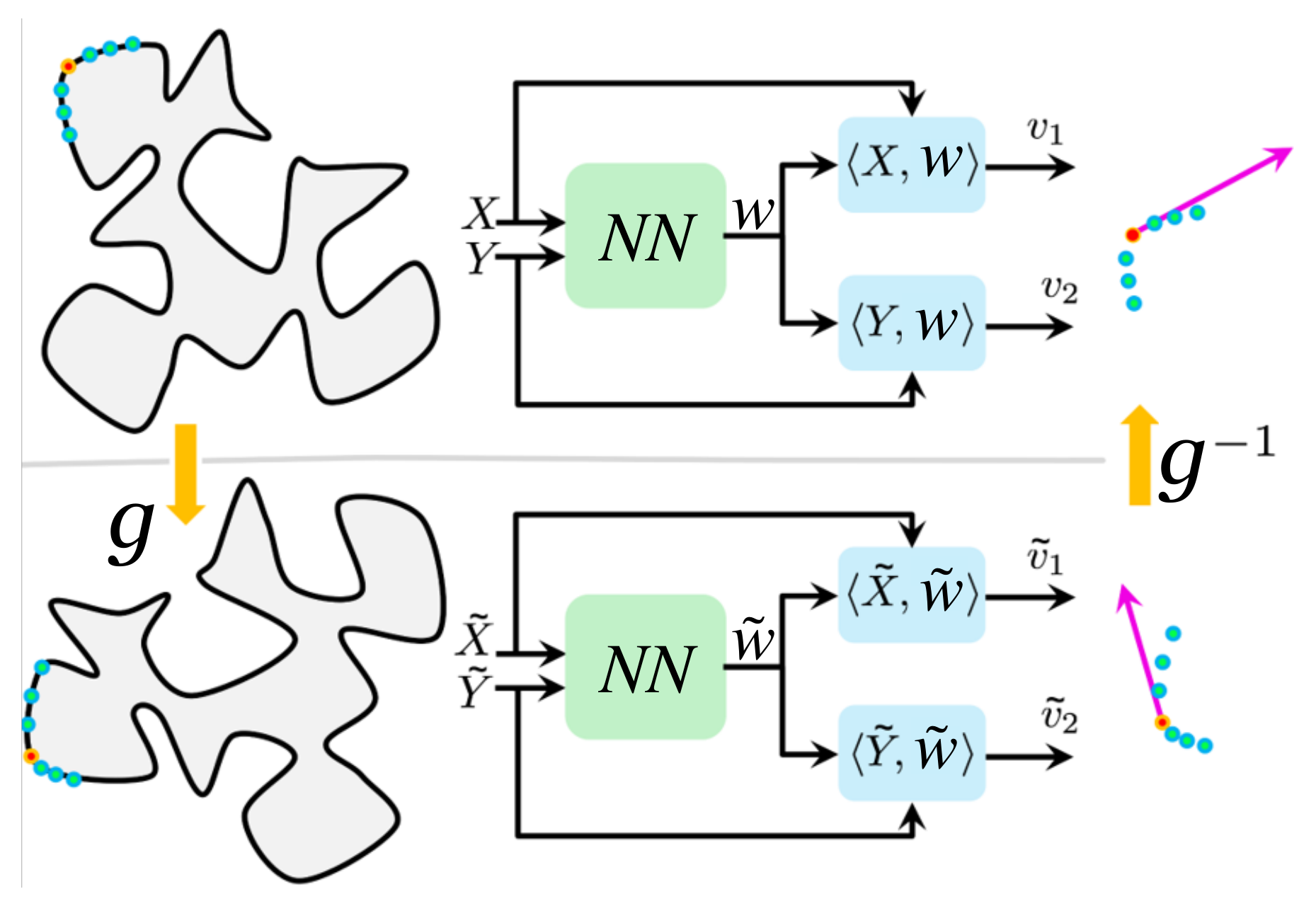}
    \caption{Conceptual illustration of the learned operator construction. A neural network predicts coefficients from sampled curve coordinates, defining a shared linear action on both coordinate channels. Training penalizes deviations of the resulting coordinate responses from equivariance under geometric transformations.}
    \label{fig:operator_construction}
\end{figure}

\begin{figure}[t]
    \centering
    \includegraphics[
        width=\columnwidth,
        trim={0in 0.28in 0in 0in},
        clip
    ]{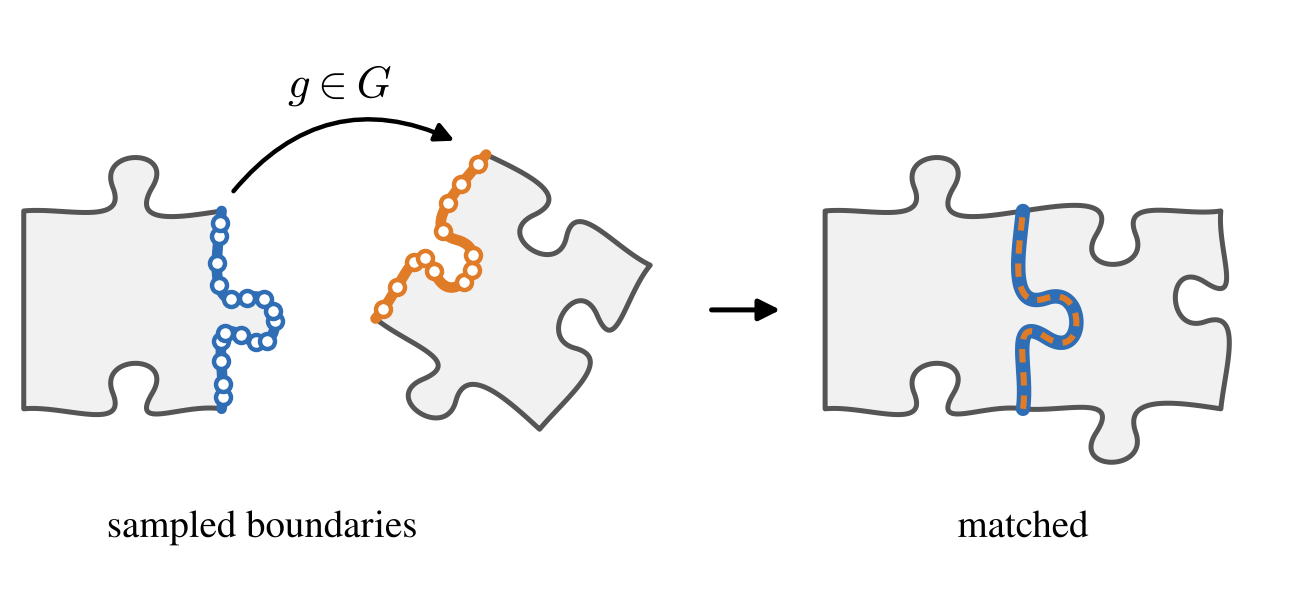}
    \caption{Jigsaw-puzzle matching as a motivation
    for invariant contour analysis. Sampled boundary
    fragments are matched despite unknown relative
    transformations.}
    \label{fig:jigsaw_motivation}
\end{figure}

Planar curves arise in vision as finite ordered point samples, for instance, along object boundaries in images. Their sampling may be nonuniform, and their coordinates may be affected by measurement or discretization errors.
A familiar example is solving jigsaw puzzles, where matching pieces requires comparing partial boundaries under unknown relative transformations (Fig.~\ref{fig:jigsaw_motivation}).
Although invariant differentiation is well defined in the continuous setting, its numerical realization from such observations is not uniquely prescribed by the underlying geometry. Classical methods, including finite differences and local polynomial fitting~\cite{fornberg1988generation,cazals2005estimating}, provide numerical approximations whose accuracy can deteriorate under irregular sampling and coordinate perturbations~\cite{ahnert2007numerical,PWHY2009}. The difficulty is particularly pronounced when differential quantities involve higher-order derivatives or nonlinear normalizations. Indeed, even first-order differentiation with respect to similarity- or equi-affine-invariant arc length involves second-order information in an arbitrary curve parameter~\cite{Olver1995,olver1999classical}.

We learn a semi-local operator through geometric self-supervision, rather than prescribing a numerical stencil or directly predicting invariants. Related approaches learn invariant curve representations
and scalar quantities~\cite{PWK2017,VK2023}, or data-dependent discretizations for PDEs and mesh-free settings~\cite{barsinai2019discretizations, Starepravo2026}. Transformations and independent samplings encourage coordinate-response equivariance and discretization consistency. Without analytical derivative or curve-parameter supervision, the resulting operator empirically approximates group-specific invariant differentiation up to a global scale.

A neural predictor maps each finite ordered neighborhood to coefficients that adapt to local geometry and sampling, within a prescribed weighted-difference operator. Although training constrains only coordinate responses, the coefficients define a linear action on arbitrary sampled fields for a fixed curve. Reusing the same
geometry-dependent coefficients also enables successive application without recomputation. Figure~\ref{fig:operator_construction} illustrates the construction and its transformation behavior.

\noindent\textbf{Contributions.}
Our main contributions are summarized as follows:
\begin{itemize}
    \item We introduce a self-supervised framework for learning semi-local geometric differential operators from sampled planar curves. Transformation equivariance of the coordinate responses and consistency across independent samplings provide the learning signal, without analytical derivative supervision, within a common formulation for Euclidean, similarity, and equi-affine geometries.

    \item We demonstrate that the learned operators approximate differentiation with respect to group-specific invariant arc length, up to a global scale. Their geometry-dependent coefficients define a linear action on sampled fields for a fixed curve, enabling differentiation of previously unseen scalar fields and higher-order derivatives through successive application of the same first-order operator.

    \item We characterize the learned operators through analytical-reference accuracy, transformation and sampling consistency, and stability under coordinate perturbations. We further demonstrate their applicability to zero-shot partial-contour matching and reference-based completion on MPEG-7 using equi-affine differential signatures.
\end{itemize}

\section{Related Work}
\label{sec:related_work}

\paragraph{Differential invariants and numerical geometry.}
Classical invariant theory provides differential and joint-invariant signatures for planar curves~\cite{Olver1995,olver1999classical,FelsOlver1999, calabi1998differential,Olver2001}. Related work addresses partial occlusion~\cite{BrucksteinKLP1992,BrucksteinHNR1993}, semi-local invariants~\cite{BrucksteinRW1997}, and numerically invariant signatures~\cite{Boutin2000,HoffOlver2013}. Numerical differentiation employs finite differences~\cite{fornberg1988generation}, polynomial fitting~\cite{cazals2005estimating}, and integral invariants~\cite{PWHY2009,Manay2006}, with known challenges arising from digitization and noise~\cite{WorringSmeulders1993,Chartrand2011}. Our work uses classical invariant differentiation to interpret a discrete operator learned from sampled observations.

\paragraph{Learning invariant curve representations.}
Pai et al.~\cite{PWK2017} learned invariant scalar functions on planar curves through transformation-based supervision, while Velich et al.~\cite{VK2022,VK2023} investigated learning invariant arc length, curvature, and differential signature components. In contrast, we learn a semi-local discrete differentiation operator through geometric self-supervision. Its coefficients produce coordinate responses trained to obey the prescribed equivariant transformation law and define a reusable linear action on other sampled fields.

\paragraph{Learned differential operators.}
PDE-Net~\cite{long2018pdenet} learns moment-constrained differential filters, while Bar-Sinai et al.~\cite{barsinai2019discretizations} optimize data-dependent discretizations for coarse-resolution PDE simulation. For geometric data, Pang et al.~\cite{Pang2024NeuralLaplacian} learn point-cloud Laplacians from reference mesh operators, while Smirnov and Solomon~\cite{SmirnovSolomon2021} learn geometry-dependent Hodge-star operators for spectral analysis. Starepravo et al.~\cite{Starepravo2026} learn mesh-free operators through self-supervised polynomial consistency. In contrast, we learn semi-local operators on planar curves through coordinate-response equivariance and independent-resampling consistency, without analytical derivative supervision or curve-parameter values.

\paragraph{Equivariant learning.}
Equivariance can be enforced architecturally, as in group-equivariant convolutions~\cite{cohen2016group} and matrix-group equivariant MLPs~\cite{finzi2021emlp}, or encouraged through self-supervised transformation tasks~\cite{dangovski2022equivariant}. Rather than constraining the predictor architecture, we penalize the lack of equivariance through the transformation law of coordinate responses and consistency across independently sampled observations.

\section{Method}
\label{sec:method}

\subsection{Invariant Differentiation}
\label{sec:invariant_differentiation}

Let $\gamma:I\to\mathbb{R}^2$ be a sufficiently smooth, regular planar curve, with $\gamma'(t)\neq 0$. We consider the orientation-preserving Euclidean, similarity, and equi-affine transformation groups. For $g\in G$, the action on a point $p\in\mathbb{R}^2$ is $g\cdot p=A_gp+b_g$, where $A_g$ is a rotation, a positive scalar multiple of a rotation, or a unit-determinant matrix, respectively.

For each group $G$, let $ds_G=\rho_G[\gamma](t)\,dt$ denote the corresponding invariant line element~\cite{Olver1995,olver1999classical}. The signed Euclidean curvature is
\begin{eqnarray}
\kappa_{\mathrm E}[\gamma]
&=&
\frac{\det(\gamma',\gamma'')}
{\|\gamma'\|_2^3},
\label{eq:euclidean_curvature}
\end{eqnarray}
where $\det(u,v)$ denotes the determinant with columns $u$ and $v$. The invariant arc-length densities are
\begin{eqnarray}
\rho_{\mathrm E}[\gamma] &=&
    \|\gamma'\|_2,\cr
\rho_{\mathrm S}[\gamma] &=&
    |\kappa_{\mathrm E}|\|\gamma'\|_2,\cr
\rho_{\mathrm{EA}}[\gamma] &=&
    |\kappa_{\mathrm E}|^{1/3}\|\gamma'\|_2.
\label{eq:arc_length_densities}
\end{eqnarray}

These quantities are defined on regular arcs with positive density. In particular, similarity and equi-affine invariant differentiation require nonvanishing Euclidean curvature and are undefined at inflection points. The numerical treatment of near-degenerate configurations is detailed in the supplementary material.

For a sufficiently smooth field $f:I\to\mathbb{R}^m$ along $\gamma$, the corresponding invariant differentiation operator is
\begin{eqnarray}
D_G[\gamma]f
&:=&
\frac{df}{ds_G}
\,=\,
\frac{1}{\rho_G[\gamma]}\frac{df}{dt}.
\label{eq:invariant_operator}
\end{eqnarray}
Its dependence on $\gamma$ determines the differentiation coordinate, while $f$ is the field on which it acts. Since $\rho_G[g\cdot\gamma]=\rho_G[\gamma]$, the operator satisfies, for vector fields $f:I\to\mathbb{R}^2$,
\begin{eqnarray}
D_G[g\cdot\gamma](A_gf)
&=&
A_gD_G[\gamma]f.
\label{eq:operator_equivariance}
\end{eqnarray}
It is also independent of orientation-preserving reparameterizations at corresponding curve points.

Applying $D_G[\gamma]$ to the curve coordinates yields the equivariant vector field
\begin{equation}
v_G[\gamma]
:=
D_G[\gamma]\gamma
=
\frac{\gamma'}{\rho_G[\gamma]},
\qquad
v_G[g\cdot\gamma]
=
A_gv_G[\gamma].
\label{eq:coordinate_derivative}
\end{equation}

In the discrete setting, we observe an ordered sampled curve $C\in\mathbb{R}^{N\times 2}$ with rows $p_i^\top$, where $p_i=\gamma(t_i)$ and $t_1<\cdots<t_N$. From these observations, we learn a curve-dependent discrete operator through geometric relations between coordinate responses, without supplying the curve-parameter values or analytical derivatives during training. We subsequently investigate whether the learned operator approximates the invariant derivative $D_G[\gamma]$ defined above.

\subsection{Learned Discrete Operator}
\label{sec:learned_operator}

Let $C\in\mathbb{R}^{N\times 2}$ denote an ordered sampled curve with rows $p_i^\top$. For each target point $p_i$, let $\mathcal{N}_i=(j_{i,1},\ldots,j_{i,W_i})$ be an ordered neighborhood of $W_i$ consecutive curve samples, including the target index $i$. For closed curves, indices are interpreted cyclically. Let $P_i\in\mathbb{R}^{W_i\times 2}$ contain the corresponding coordinates, and define the target-centered neighborhood
\[
\bar P_i=P_i-\mathbf{1}_{W_i}p_i^\top.
\]

For each group $G$, a neural coefficient predictor $\Phi_{\theta_G}$ maps this neighborhood to data-dependent operator coefficients,
\begin{equation}
\boldsymbol{\alpha}_i
=\Phi_{\theta_G}(\bar P_i)\in\mathbb{R}^{W_i},
\qquad
\boldsymbol{w}_i
=\frac{1}{W_i}\boldsymbol{\alpha}_i.
\label{eq:learned_coefficients}
\end{equation}
We implement the predictor using a Transformer encoder~\cite{Vaswani2017} with positional encodings based on the ordering of samples within the neighborhood. A shared output head predicts one coefficient per sample, allowing the neighborhood cardinality to vary.

Let $F\in\mathbb{R}^{N\times d}$ denote a sampled field, with values $f_j\in\mathbb{R}^d$ at the curve samples. We define the learned discrete operator by
\begin{eqnarray}
\bigl(\widehat D_{\theta_G}[C]F\bigr)_{i,:}^{\top}
&=&
\sum_{\ell=1}^{W_i}
w_{i,\ell}
\bigl(f_{j_{i,\ell}}-f_i\bigr).
\label{eq:learned_field_action}
\end{eqnarray}
The coefficients depend on the sampled curve $C$, independently of the field $F$ on which the operator acts. In particular, for the coordinate field $F=C$,
\begin{equation}
\widehat v_{G,i}
:=
\bigl(\widehat D_{\theta_G}[C]C\bigr)_{i,:}^{\top}
=
\bar P_i^\top\boldsymbol{w}_i.
\label{eq:learned_coordinate_action}
\end{equation}
This coordinate response is constrained through geometric relations during training. Its agreement with the canonical invariant derivative $v_G[\gamma](t_i)$ from
\eqref{eq:coordinate_derivative} is evaluated empirically.

For a closed sampled curve, the local actions define a sparse, geometry-dependent matrix $L_{\theta_G}(C)\in\mathbb{R}^{N\times N}$ satisfying
\begin{equation}
\widehat D_{\theta_G}[C]F
=
L_{\theta_G}(C)F,
\qquad
L_{\theta_G}(C)\mathbf{1}_N=0.
\label{eq:discrete_operator_matrix}
\end{equation}
Thus, for fixed $C$, the operator is linear in $F$ and annihilates constant fields. Target centering makes the coefficient matrix exactly invariant to translations of $C$.

\paragraph{Action on smooth fields.}
For any affine scalar field $f(p)=a^\top p+b$, the discrete operator satisfies
\[
\bigl(L_{\theta_G}(C)F\bigr)_i
=
a^\top\widehat v_{G,i},
\qquad F_j=f(p_j).
\]
Consequently, agreement of the learned coordinate response with the canonical invariant derivative extends directly to affine scalar fields. For a general smooth scalar field along the curve, let $\delta_{i,\ell}$ denote the signed $G$-invariant arc-length offset from the target to sample $j_{i,\ell}$, and define
\[
M_{r,i}
=
\sum_{\ell=1}^{W_i}
w_{i,\ell}\delta_{i,\ell}^{r}.
\]
A Taylor expansion about the target gives
\begin{equation}
\begin{aligned}
\bigl(L_{\theta_G}(C)F\bigr)_i
-f_s(s_i)
&=(M_{1,i}-1)f_s(s_i)\\
&\quad+\frac{M_{2,i}}{2}f_{ss}(s_i)
+R_{3,i},
\end{aligned}
\label{eq:field_consistency}
\end{equation}
where $s_i=s_G(t_i)$ and, for bounded third
derivatives,
\[
|R_{3,i}|
\leq
\frac{\|f_{sss}\|_\infty}{6}
\sum_{\ell=1}^{W_i}
|w_{i,\ell}|\,|\delta_{i,\ell}|^3.
\]
This identifies the stencil moments governing differentiation of unseen smooth fields. These moments are not explicitly constrained during training; their empirical behavior is examined in Section~\ref{sec:unseen_fields}.

\subsection{Self-Supervised Learning}
\label{sec:self_supervised_learning}

\begin{figure}[t]
    \centering
    \includegraphics[width=\columnwidth,
        trim={0.0in 3.9in 0.0in 0.0in},
        clip]
    {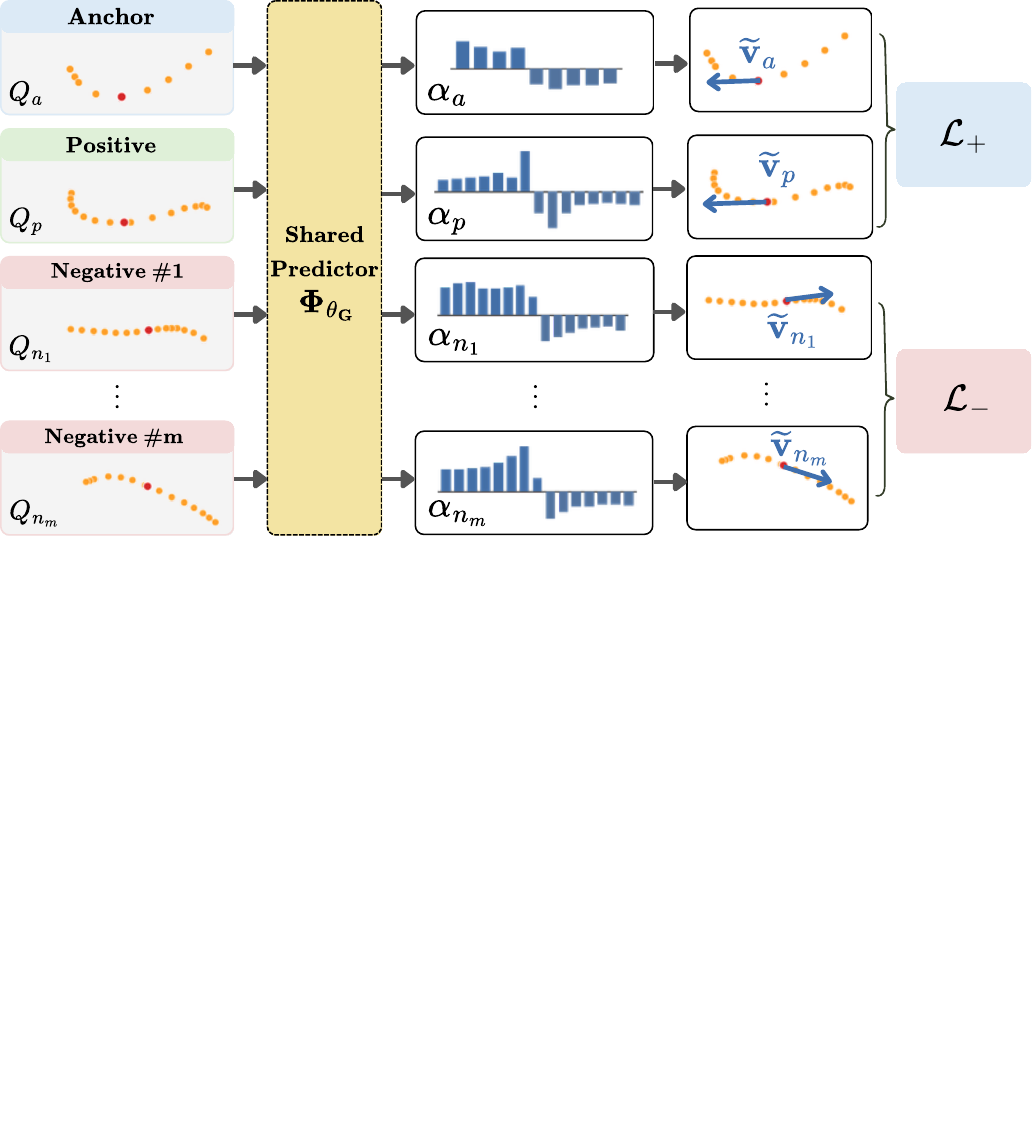}
    \caption{Self-supervised learning of semi-local
    differential operators. Anchor and positive
    neighborhoods sample corresponding geometry
    under a known transformation, while negatives
    come from unrelated curves. The shared predictor
    $\Phi_{\theta_G}$ produces coefficients
    $\boldsymbol{\alpha}_r$ defining responses
    $\widetilde{\mathbf v}_r$. Training promotes
    transformation equivariance ($\mathcal L_+$)
    and margin separation ($\mathcal L_-$).}
    \label{fig:self_supervised_training}
\end{figure}

We train the coefficient predictor using geometric relations between sampled observations, following transformation-based contrastive learning of planar curve representations~\cite{PWK2017,VK2023}. No analytical derivatives are used as training targets.

\paragraph{Training observations.}
Given a densely sampled curve $C$, target $p_c$,
and $g\in G$, we independently sample $C$ and
$g\cdot C$ nonuniformly, retaining corresponding
targets $p_c$ and $g\cdot p_c$. The anchor and
positive neighborhoods $P_a,P_p$ share local
geometry but may differ in sampling and cardinality.
We draw $m$ negatives $P_{n_1},\ldots,P_{n_m}$
from unrelated curves, without anchor correspondences.

Each neighborhood $P_r$,
$r\in\{a,p,n_1,\ldots,n_m\}$, is centered at its
target $p_{c,r}$ and independently relocated:
\begin{equation}
Q_r=P_r-\mathbf{1}_{W_r}p_{c,r}^{\top}
+\mathbf{1}_{W_r}\tau_r^\top,
\label{eq:training_preprocessing}
\end{equation}
where $W_r$ is the neighborhood cardinality and
$\tau_r\in\mathbb{R}^2$ is a random translation.
Relocation preserves relative sample geometry.
We denote the training tuple by
$\mathcal{T}=(Q_a,Q_p,Q_{n_1},\ldots,Q_{n_m},g)$.

\paragraph{Learning objective.}
For each relocated neighborhood, the coefficient predictor produces the weighted coordinate response
\begin{equation}
\widetilde v_r
=
\frac{1}{W_r}
Q_r^\top\Phi_{\theta_G}(Q_r)
\in\mathbb{R}^2.
\label{eq:training_response}
\end{equation}

Motivated by the equivariance relation in \eqref{eq:coordinate_derivative}, we encourage the positive response to agree with the transformed anchor response:
\begin{equation}
\mathcal{L}_{+}
=
\|A_g\widetilde v_a-\widetilde v_p\|_2^2.
\label{eq:positive_loss}
\end{equation}

Independent sampling promotes consistency across discretizations, while independent relocations discourage absolute-position dependence, including
contributions from nonzero coefficient sums. Setting $\tau_r=0$ recovers the target-centered inference response in~\eqref{eq:learned_coordinate_action}. The relocation ablation is provided in the supplementary material.

The positive term alone admits collapsed solutions, including identically zero responses. We therefore introduce a margin-based contrastive term~\cite{Chopra2005,LeCun2006, Hadsell2006}:
\begin{equation}
\mathcal{L}_{-}
=
\frac{1}{m}
\sum_{k=1}^{m}
\max\left\{
0,\,
\mu-\|\widetilde v_a-\widetilde v_{n_k}\|_2^2
\right\},
\label{eq:negative_loss}
\end{equation}
where $\mu>0$ is a squared-distance margin.

The complete training objective is
\begin{equation}
\mathcal{L}(\theta_G;\mathcal{T})
=
\beta\mathcal{L}_{+}
+
(1-\beta)\mathcal{L}_{-},
\qquad \beta\in[0,1].
\label{eq:training_objective}
\end{equation}
A separate model is trained for each transformation group, using the same operator representation and learning objective. Figure~\ref{fig:self_supervised_training} illustrates the self-supervised training procedure.

\paragraph{Geometric characterization.}
The positive term penalizes deviations of the coordinate response from equivariance, while the negative term penalizes collapsed solutions. These relations do not, however, uniquely determine the canonical invariant derivative. The remaining ambiguity can be characterized geometrically.

\noindent\textbf{Proposition 1}
(Characterization up to an invariant scalar).
Let $U_G[\gamma]$ be a tangent-valued, $G$-equivariant vector field on admissible regular planar curves. Then there exists a unique scalar field $a_G[\gamma](t)$ such that
\begin{equation}
U_G[\gamma](t)
=
a_G[\gamma](t)\,v_G[\gamma](t),
\qquad 
a_G[g\cdot\gamma](t)
=
a_G[\gamma](t).
\label{eq:invariant_scalar_characterization}
\end{equation}

The proof is provided in the supplementary material. Tangency is an assumption of the proposition, not a constraint enforced by our training objective; equivariance also permits a nonconstant invariant
scalar gauge. We therefore examine both properties empirically in Section~\ref{sec:analytical_accuracy}, after fitting one signed global scale on curve-disjoint validation data.

Since the coefficients are determined by the original sampled curve, the same operator can act on other fields and be applied successively. For a sampled field $F$, we define
\begin{equation}
\widehat D_{\theta_G}^{(k)}[C]F
=
L_{\theta_G}(C)^k F,
\qquad k\geq 1.
\label{eq:operator_composition}
\end{equation}
The coefficient matrix is constructed from the original curve and is not recomputed from the intermediate differentiated fields. We evaluate the accuracy of this construction for higher-order coordinate derivatives and previously unseen scalar fields in the experiments.
\section{Experiments}
\label{sec:experiments}

\subsection{Experimental Setup}
\label{sec:experimental_setup}

\paragraph{Datasets.}
Training, validation, and test sets contain disjoint closed planar curves extracted from level sets of smoothed grayscale images, following Velich and Kimmel~\cite{VK2023}. Analytical evaluation uses independent periodic quintic splines and closed Fourier curves with maximum harmonic order $K\in\{3,8,12\}$. We also use MPEG-7 CE-Shape-1
Part B~\cite{latecki2000shape}, comprising 1,400 silhouettes across 70 categories, represented by their largest external boundaries. No retraining is performed on evaluation datasets.
Analytical curves exclude curvature degeneracies, ensuring well-defined similarity and equi-affine derivatives. Real contours retain near-degenerate regions with numerical stabilization where needed.
Extraction, preprocessing, and failure handling are detailed in the supplementary material.

\paragraph{Models and implementation.}
We train one predictor per geometry using the objective of Section~\ref{sec:self_supervised_learning} and L-BFGS~\cite{LiuNocedal1989}, with $\mu=1$, $\beta=0.8$, and $m=3$ negatives. Each uses a single-layer Transformer (embedding
dimension 32, four attention heads, feedforward dimension 64) with a shared coefficient head. All models use $W=15$ and remain frozen during
evaluation. Further details appear in the supplementary material.

\paragraph{Baselines.}
We compare against seven-point interpolatory finite differences (FD7) and local polynomial regression (Poly2, Poly3, Poly4) following the
Savitzky--Golay approach~\cite{SavitzkyGolay1964}. Polynomial baselines either compose first-order stencils (C) or directly estimate higher derivatives from fitted polynomial jets (D). Composed methods use $W=15$, matching our effective supports of 15/29/43 points across orders one
through three. Direct Poly4 uses $W=15$, while downstream matching additionally uses direct Poly4 with $W=25$ (Poly4-25). FD7 uses $W=7$.

For downstream matching, we retrain Deep Signatures~\cite{VK2022}, which learns invariant arc length and curvature, using the authors'
public code and data, with validation-selected checkpoints. Neither training pipeline uses Gaussian coordinate-noise augmentation; noise is introduced only at test time. All methods use common underlying observations.

\subsection{Accuracy Against Analytical References}
\label{sec:analytical_accuracy}

We assess whether the learned operators approximate canonical invariant differentiation by comparing their first three successive coordinate derivatives with analytical references $D_G^k\gamma$, $k=1,2,3$, for
$G\in\{\mathrm{E},\mathrm{S},\mathrm{EA}\}$. These references are used only for post-training calibration and evaluation.

On nonuniformly sampled periodic quintic splines and Fourier curves, we report per-curve NRMSE: the RMS Euclidean error divided by the RMS
magnitude of the analytical derivative.

\paragraph{Global scale calibration.}
To account for the remaining scalar ambiguity, we fit one signed scale factor per geometry on curve-disjoint validation data:
\begin{equation}
c_G^{\mathrm{val}}
=
\arg\min_{c\in\mathbb R}
\sum_{i\in\mathcal S_{\mathrm{val}}}
\left\|
c\,\widehat v_{G,i}-v_{G,i}
\right\|_2^2,
\label{eq:global_scale_calibration}
\end{equation}
where $\widehat v_{G,i}$ is the uncalibrated coordinate response and $v_{G,i}$ its analytical reference. The factor is applied to the first-order operator before composition and fixed across test
curves, without sample-dependent rescaling or sign alignment.

For diagnostic purposes only, we also compute test-optimal factors. Their relative differences from the validation factors are $5\cdot10^{-4}\%$, $2\cdot10^{-4}\%$, and $5\cdot10^{-4}\%$ for Euclidean, similarity, and equi-affine geometry, respectively, and remain below $10^{-3}\%$ in four independently trained models. This supports global scale transfer on the tested curves, although equivariance alone does not guarantee a constant scale.

\paragraph{Pointwise tangent alignment.}
On held-out analytical curves, the normal component has median [99th percentile] magnitude $0.0028[0.018]\%$ relative to the response, with a maximum of $0.034\%$ (at most $0.044\%$ across four independently trained models). After calibration by a single global constant, median pointwise scale deviations are at most $0.02\%$, with 99th percentiles at most $0.21\%$ in similarity and equi-affine geometry (at most $0.026\%$ and $0.27\%$ across the independently trained models). The supplementary material reports per-model values and characterizes how the pointwise scale varies with curvature and local sampling density.

\begin{table}[t]
\centering
\caption{Accuracy of validation-calibrated learned operators against analytical references on clean, nonuniformly sampled curves. Entries report the median [90th percentile] of per-curve NRMSE (\%, lower is better).}
\label{tab:analytical_accuracy}
\begingroup
\scriptsize
\setlength{\tabcolsep}{1.5pt}
\renewcommand{\arraystretch}{1.12}

\begin{tabular*}{\columnwidth}{
@{}ll@{\extracolsep{\fill}}ccc@{}
}
\toprule[0.8pt]
Geometry & Curves
& $D_G^1$ & $D_G^2$ & $D_G^3$ \\
\midrule[0.55pt]

\multirow{4}{*}{\textit{Euclidean}}
& Quintic
& $0.005\,[0.008]$ & $0.085\,[0.135]$ & $0.820\,[1.03]$ \\
& Fourier $K=3$
& $0.002\,[0.003]$ & $0.011\,[0.020]$ & $0.044\,[0.076]$ \\
& Fourier $K=8$
& $0.005\,[0.006]$ & $0.069\,[0.081]$ & $0.497\,[0.608]$ \\
& Fourier $K=12$
& $0.008\,[0.009]$ & $0.159\,[0.183]$ & $1.38\,[1.59]$ \\

\specialrule{0.4pt}{3pt}{3pt}

\multirow{4}{*}{\textit{Similarity}}
& Quintic
& $0.049\,[0.083]$ & $0.139\,[0.205]$ & $2.05\,[2.58]$ \\
& Fourier $K=3$
& $0.005\,[0.007]$ & $0.007\,[0.011]$ & $0.039\,[0.058]$ \\
& Fourier $K=8$
& $0.036\,[0.044]$ & $0.069\,[0.096]$ & $0.469\,[0.587]$ \\
& Fourier $K=12$
& $0.107\,[0.132]$ & $0.213\,[0.323]$ & $1.38\,[2.05]$ \\

\specialrule{0.4pt}{3pt}{3pt}

\multirow{4}{*}{\textit{Equi-affine}}
& Quintic
& $0.016\,[0.028]$ & $0.295\,[0.478]$ & $3.17\,[3.96]$ \\
& Fourier $K=3$
& $0.002\,[0.004]$ & $0.006\,[0.009]$ & $0.046\,[0.076]$ \\
& Fourier $K=8$
& $0.012\,[0.015]$ & $0.168\,[0.208]$ & $1.35\,[1.63]$ \\
& Fourier $K=12$
& $0.034\,[0.042]$ & $0.703\,[0.905]$ & $3.45\,[4.90]$ \\
\bottomrule[0.8pt]
\end{tabular*}
\endgroup
\end{table}

\begin{figure}[t]
    \centering
    \includegraphics[
        width=\columnwidth,
        trim={0.0in 1.0in 0.0in 0.0in},
        clip
    ]{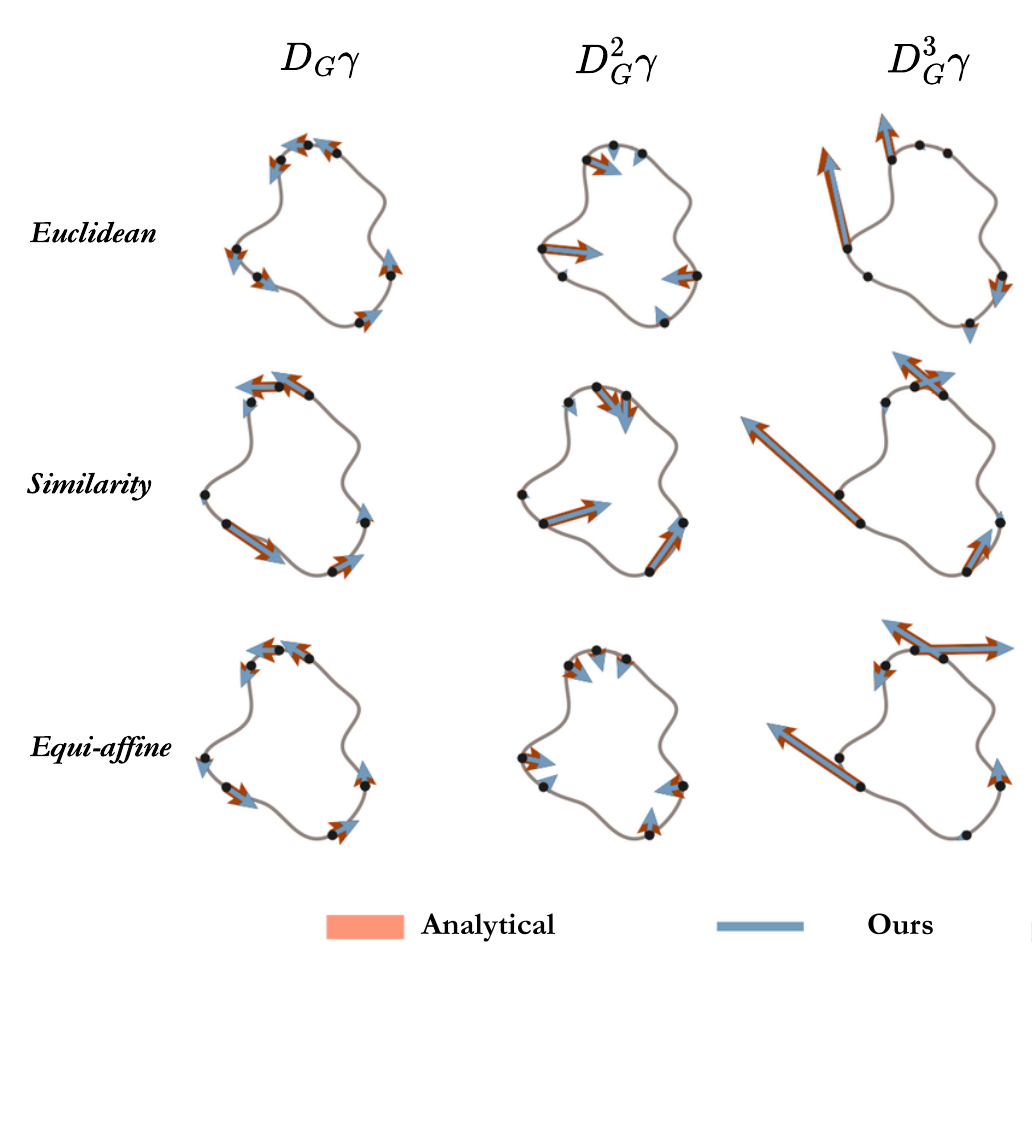}
    \caption{Visualization of learned invariant
    differentiation on a held-out planar curve.}
    \label{fig:geometric_derivatives}
\end{figure}

Table~\ref{tab:analytical_accuracy} shows close
agreement with analytical derivatives through
third order. Errors generally increase with
Fourier harmonic complexity, reaching a median
of $3.45\%$ [90th percentile: $4.90\%$] for
equi-affine differentiation at $K=12$.
Figure~\ref{fig:geometric_derivatives}
visualizes the learned derivatives alongside
their analytical references.

\paragraph{Comparison with classical estimators.} 
On the same clean curves at $N=526$, the pooled median NRMSEs (\%) for orders one through three are $0.0091/0.11/0.95$ (Ours),
$0.0019/0.37/2.6$ (Poly4-15), and $5\cdot10^{-8}/7\cdot10^{-5}/0.0011$ (FD7). FD7 achieves substantially higher accuracy on
these smooth, noise-free curves, as expected from high-order polynomial interpolation. Poly4-15 is more accurate at first order,
whereas ours achieves lower errors in 8/12 second-order and all 12 third-order geometry-curve-family settings.

To account for the expanding support of our composed operator, we additionally compare against direct Poly4 fits over $W=15,29,43$
points at orders one through three, respectively. Our operator achieves lower errors in 10/12 second-order settings and all 12 third-order
settings under this effective-support comparison. The complete per-geometry results and support configurations appear in the supplementary
material. Subsequent experiments investigate noise stability and transfer to rasterized contours.

\subsection{Equivariance and Resampling Consistency}
\begin{table}[t]
\centering
\caption{Equivariance and independent-resampling
consistency on level-set curves and MPEG-7
contours. Entries report median [90th percentile]
relative vector discrepancies (\%, lower is better).}
\label{tab:equivariance_resampling}

\begingroup
\scriptsize
\setlength{\tabcolsep}{2pt}
\renewcommand{\arraystretch}{1.12}

\begin{tabular*}{\columnwidth}{
@{}ll@{\extracolsep{\fill}}cc@{}
}
\toprule[0.8pt]
Dataset & Geometry
& Equivariance & Resampling \\
\midrule[0.55pt]

\multirow{3}{*}{Level-set}
& Euclidean
& $0.0032\,[0.027]$
& $0.042\,[0.29]$ \\
& Similarity
& $0.11\,[0.48]$
& $1.5\,[4.5]$ \\
& Equi-affine
& $0.086\,[0.57]$
& $0.52\,[1.4]$ \\

\specialrule{0.4pt}{3pt}{3pt}

\multirow{3}{*}{MPEG-7}
& Euclidean
& $0.0043\,[0.035]$
& $0.047\,[0.45]$ \\
& Similarity
& $0.15\,[0.69]$
& $1.9\,[5.0]$ \\
& Equi-affine
& $0.11\,[0.84]$
& $0.68\,[1.7]$ \\

\bottomrule[0.8pt]
\end{tabular*}
\endgroup
\end{table}
On held-out level-set curves and MPEG-7 contours, we measure equivariance by the relative discrepancy between responses on transformed neighborhoods and transformed original responses. Resampling consistency
is the symmetric relative discrepancy between responses from independent samplings at a common target, normalized by their average magnitude.

Table~\ref{tab:equivariance_resampling} shows low equivariance discrepancies and larger resampling discrepancies, particularly in
similarity geometry. Unlike Table ~\ref{tab:analytical_accuracy}, these results measure consistency on level-set and rasterized contours rather than analytical accuracy on smooth curves. Comparable results across datasets indicate
transfer to MPEG-7 without retraining.

\subsection{Generalization to Unseen Scalar Fields}
\label{sec:unseen_fields}

We investigate whether the learned operators differentiate scalar fields not encountered during training, a property not guaranteed by agreement
on coordinate functions. For each geometry $G\in\{\mathrm{E},\mathrm{S},\mathrm{EA}\}$, we apply the frozen operator $L_{\theta_G}(C)$ to four smooth fields: the bilinear function
$f(x,y)=xy$, two oscillatory functions of invariant arc length,
\begin{equation}
f_m(s_G)=
\sin\left(\frac{2\pi m s_G}{\ell_G}+\phi\right),
\qquad m\in\{4,8\},
\label{eq:probe_fields}
\end{equation}
where $\ell_G$ is the total invariant arc length, and an asymmetric eighth-degree polynomial in the planar coordinates. These fields probe
nonlinear spatial variation and intrinsic frequencies. Exact invariant arc length is used only to construct the test fields and
analytical references.

\begin{figure}[t]
    \centering
    \includegraphics[width=\columnwidth]
        {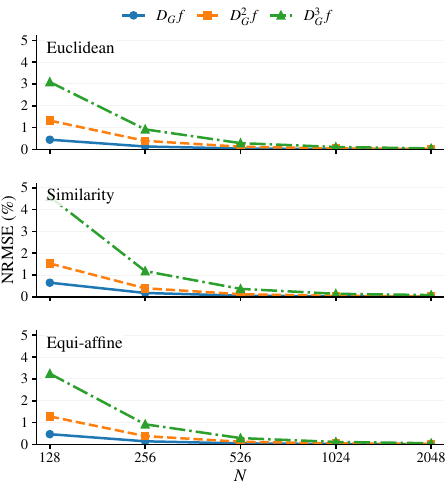}
    \caption{Differentiation of previously unseen scalar
    fields under sampling refinement.}
    \label{fig:fields_conv}
\end{figure}

We evaluate the first three derivative orders on nonuniformly sampled held-out curves under increasing sampling resolutions.
The frozen operator is applied successively without separate predictors or analytical intermediate derivatives. We report median NRMSE across
observations, computed as the geometric mean over four fields per observation, relative to analytical derivatives as in Section~\ref{sec:analytical_accuracy}.

Figure~\ref{fig:fields_conv} shows decreasing errors under sampling refinement through third order. In equi-affine geometry, median third-order NRMSE falls from $3.24\%$ at $N=128$ to $0.050\%$
at $N=2048$. While coordinate responses determine the action on affine fields, nonlinear accuracy also depends on higher-order stencil moments,
which are not constrained during training.

\paragraph{Stencil consistency and refinement.}
The learned operators exhibit small low-order stencil-moment defects, with third-order moments accounting for much of the first-order error on
the tested oscillatory fields. Classical estimators remain more accurate on finely sampled clean curves, while our operator is competitive at coarse resolution. Detailed diagnostics appear in the supplementary material.

\subsection{Robustness to Coordinate Noise}
\label{sec:noise_robustness}

\begin{figure}[t]
    \centering
    \includegraphics[width=\columnwidth]
        {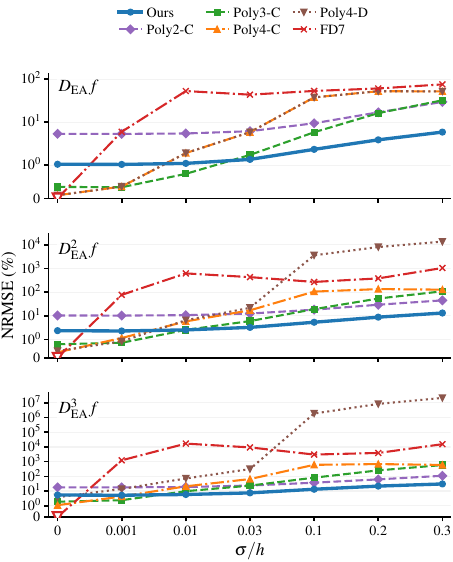}
    \caption{Robustness of equi-affine differentiation
    under coordinate noise at $N=256$.}
    \label{fig:noise_robustness}
\end{figure}

We perturb sampled curve coordinates with independent Gaussian noise of standard deviation $\sigma$, for seven levels of $\sigma/h$ between $0$ and $0.3$, where $h$ is the characteristic inter-sample spacing.
We evaluate the first three derivative orders on the bilinear and two oscillatory fields from Section~\ref{sec:unseen_fields}, reporting the median geometric-mean NRMSE across the three fields.
Figure~\ref{fig:noise_robustness} presents the equi-affine results at $N=256$. Additional geometries, resolutions, and wider-support
baselines appear in the supplementary material.

Figure~\ref{fig:noise_robustness} reveals a clear
accuracy--robustness trade-off. Classical estimators
attain higher accuracy on clean observations, but
their errors grow rapidly under coordinate noise,
particularly at higher differentiation orders.
In contrast, our operator exhibits more gradual
error growth and achieves the lowest NRMSE among
the compared methods at $\sigma/h\in\{0.03,0.1,0.2,0.3\}$ across all three orders.

\subsection{Partial-Contour Matching and Completion}
\begin{figure}[t]
    \centering
    \includegraphics[
        width=\columnwidth,
        trim={0.0in 2.8in 0.0in 0.0in},
        clip
    ]{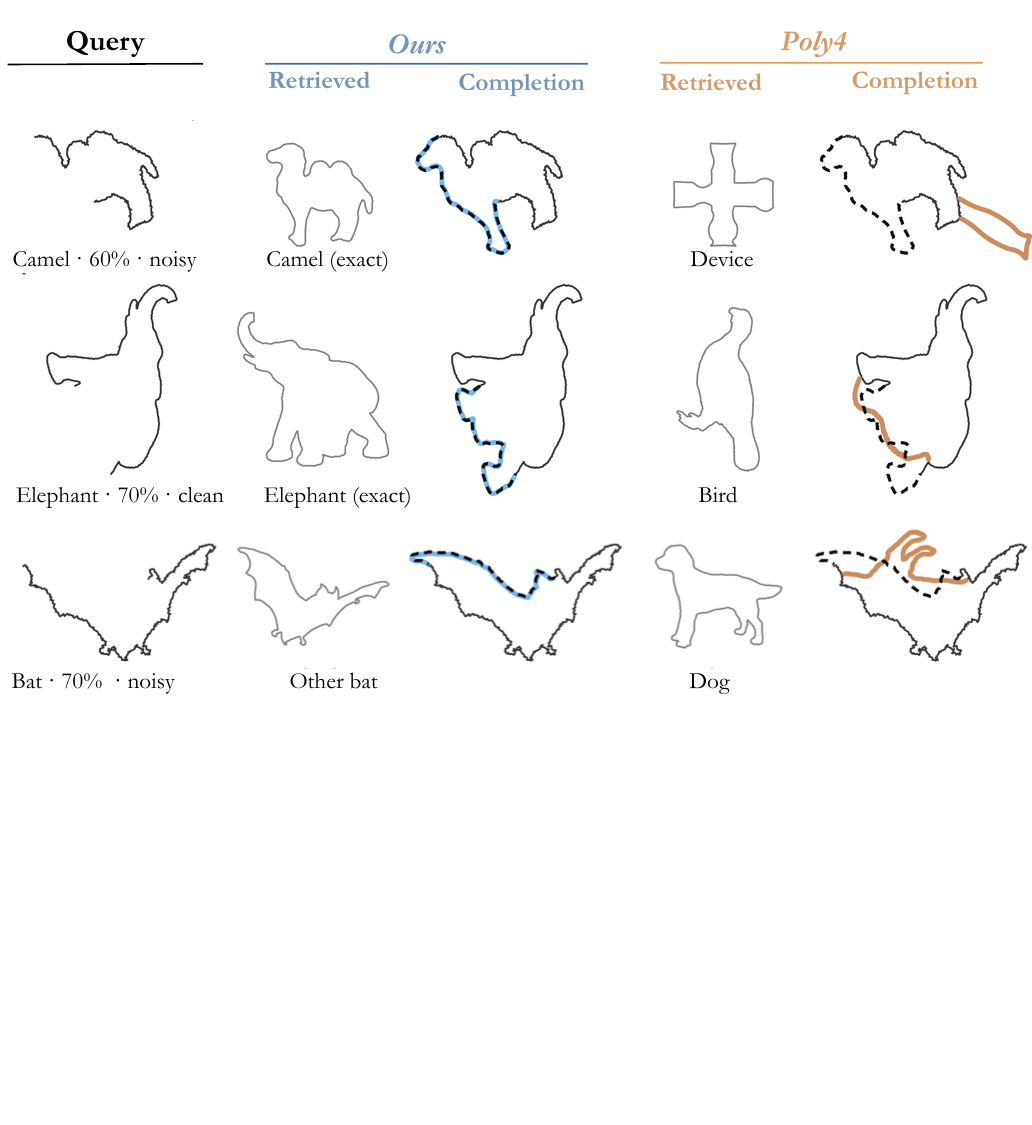}
    \caption{MPEG-7 partial-contour matching and completion
    (Ours vs.\ Poly4-25).}
    \label{fig:qualitative_completion}
\end{figure}
We evaluate reference-assisted matching and completion on MPEG-7, selecting two contours per category (140 identities) with a fixed seed. Each is queried at 60\%, 70\%, 80\%, and 90\% visibility under clean
and noisy conditions (140 queries per setting). The gallery contains all 1,400 contours, including each query's source; this is not category retrieval.

We construct equi-affine signatures from $\hat\kappa_{\mathrm{EA}}$ estimated through successive operator applications. Parameterized by estimated invariant arc length, signatures are matched to
cyclic reference subarcs over unknown starting positions and traversal directions. Correspondences initialize equi-affine registration, and the aligned reference completes the missing arc. We compare
against Deep Signatures~\cite{VK2022}, which learns invariant arc length and curvature, Poly2-C ($W=15$), and Poly4-25 ($W=25$). Matching and registration are fixed across methods, without ground-truth
correspondences or transformations at inference.

We report Success@5\% (fraction of completions with symmetric missing-boundary RMS error below 5\% of the shape's RMS radius) and silhouette IoU. Failures contribute zero IoU. Noisy queries use
$\sigma=0.5h$ per coordinate, with $h$ the mean visible-arc spacing, exceeding the range in section~\ref{sec:noise_robustness}.

Table~\ref{tab:partial_matching} shows that Deep Signatures generally leads on clean queries, whereas ours achieves the highest Success@5\% and IoU at all noisy visibility levels. At 80\% visibility under
noise, ours achieves 89.3\% success and 0.938 IoU, versus 80.7\%/0.900 for Poly2-C, 72.9\%/0.858 for Poly4-25, and 52.9\%/0.801 for Deep Signatures. Paired improvements over Poly2-C are 8.6 percentage
points in success (95\% CI: [2.9, 14.3]) and 0.037 in IoU (95\% CI: [0.011, 0.067]). Further comparisons, confidence intervals, and Top-1
results appear in the supplementary material.

\begin{table}[t]
\centering
\caption{Partial-contour matching and reference-assisted
completion on MPEG-7.}
\label{tab:partial_matching}
\begingroup
\scriptsize
\setlength{\tabcolsep}{2pt}
\renewcommand{\arraystretch}{1.08}
\resizebox{\columnwidth}{!}{%
\begin{tabular}{@{}ll cccc cccc@{}}
\toprule
 & &
 \multicolumn{4}{c}{Success@5\% $\uparrow$} &
 \multicolumn{4}{c}{IoU $\uparrow$} \\
\cmidrule(lr){3-6}
\cmidrule(l){7-10}
Cond. & Vis. &
Ours & Deep Sig. & P2-C & P4-25 &
Ours & Deep Sig. & P2-C & P4-25 \\
\midrule
\multirow{4}{*}{Clean}
 & 90\% &
 93.6 & \textbf{96.4} & 87.9 & 84.3 &
 .954 & \textbf{.964} & .945 & .919 \\
 & 80\% &
 90.7 & \textbf{97.9} & 84.3 & 83.6 &
 .939 & \textbf{.967} & .920 & .909 \\
 & 70\% &
 89.3 & \textbf{95.7} & 81.4 & 80.0 &
 .929 & \textbf{.950} & .916 & .904 \\
 & 60\% &
 \textbf{87.1} & 85.0 & 85.0 & 80.7 &
 .911 & \textbf{.929} & .920 & .882 \\
\midrule
\multirow{4}{*}{Noisy}
 & 90\% &
 \textbf{90.0} & 55.7 & 81.4 & 76.4 &
 \textbf{.945} & .844 & .900 & .870 \\
 & 80\% &
 \textbf{89.3} & 52.9 & 80.7 & 72.9 &
 \textbf{.938} & .801 & .900 & .858 \\
 & 70\% &
 \textbf{80.7} & 46.4 & 74.3 & 69.3 &
 \textbf{.911} & .777 & .871 & .861 \\
 & 60\% &
 \textbf{80.7} & 32.9 & 75.0 & 75.0 &
 \textbf{.891} & .713 & .881 & .866 \\
\bottomrule
\end{tabular}%
}

\endgroup
\end{table}
\section{Conclusion}
We learn semi-local differential operators for planar curves through self-supervised equivariance and independent-resampling consistency, without analytical derivative supervision. The operators approximate group-specific invariant differentiation up to a global scale, with a linear action on sampled fields enabling differentiation of unseen functions and successive higher orders.

\paragraph{Limitations and future work.}
We focus on planar curves under Euclidean, similarity, and equi-affine transformations. Successive application expands support and may amplify errors. More support-efficient higher-order constructions and extensions to full-affine and projective geometries, spatial curves, and surfaces remain future directions.

\section*{LLM Usage Statement}
OpenAI ChatGPT and Anthropic Claude were used to assist with manuscript editing, figure preparation, implementation and debugging of experimental scripts, and technical feedback. The research ideas and methodology were developed by the authors, who take full responsibility for the scientific content and reported results.

{
    \small
    \setlength{\bibsep}{0pt}
    \bibliographystyle{ieeenat_fullname}
    \bibliography{main}

@String(IJCV     = {IJCV})

@String(CVPR     = {CVPR})

@String(ICML     = {ICML})

@String(ICLR     = {ICLR})

@article{PWHY2009,
  author  = {Helmut Pottmann and Johannes Wallner and Qi-Xing Huang and Yong-Liang Yang},
  title   = {Integral invariants for robust geometry processing},
  journal = {Computer Aided Geometric Design},
  volume  = {26},
  number  = {1},
  pages   = {37--60},
  year    = {2009},
  doi     = {10.1016/j.cagd.2008.01.002}
}

@inproceedings{PWK2017,
  author    = {Pai, Gautam and Wetzler, Aaron and Kimmel, Ron},
  title     = {Learning invariant representations of planar curves},
  booktitle = ICLR,
  year      = {2017}
}

@inproceedings{VK2023,
  author    = {Velich, Roy and Kimmel, Ron},
  title     = {Learning Differential Invariants of Planar Curves},
  editor    = {Calatroni, Luca and Donatelli, Marco and Morigi, Serena
               and Prato, Marco and Santacesaria, Matteo},
  booktitle = {Scale Space and Variational Methods in Computer Vision},
  series    = {Lecture Notes in Computer Science},
  volume    = {14009},
  pages     = {575--587},
  publisher = {Springer},
  address   = {Cham},
  year      = {2023},
  doi       = {10.1007/978-3-031-31975-4_44},
  url       = {https://arxiv.org/abs/2303.03458v1},
}

@inproceedings{Chopra2005,
  author    = {Sumit Chopra and Raia Hadsell and Yann LeCun},
  title     = {Learning a similarity metric discriminatively, with application to face verification},
  booktitle = CVPR,
  year      = {2005},
  pages     = {539--546},
  doi       = {10.1109/CVPR.2005.202}
}

@inbook{LeCun2006,
  author    = {Yann LeCun and Sumit Chopra and Raia Hadsell and Marc'Aurelio Ranzato and Fu Jie Huang},
  title     = {A tutorial on energy-based learning},
  booktitle = {Predicting Structured Data},
  publisher = {MIT Press},
  year      = {2006},
  pages     = {1--59}
}

@book{olver1999classical,
  title     = {Classical invariant theory},
  author    = {Olver, Peter J.},
  series    = {London Mathematical Society Student Texts},
  year      = {1999},
  publisher = {Cambridge University Press}
}

@book{Olver1995,
  author    = {Olver, Peter J.},
  title     = {Equivalence, Invariants and Symmetry},
  publisher = {Cambridge University Press},
  year      = {1995}
}

@article{calabi1998differential,
  title     = {Differential and numerically invariant signature curves applied to object recognition},
  author    = {Calabi, Eugenio and Olver, Peter J. and Shakiban, Chehrzad and Tannenbaum, Allen and Haker, Steven},
  journal   = IJCV,
  volume    = {26},
  number    = {2},
  pages     = {107--135},
  year      = {1998},
  publisher = {Springer},
    doi = {10.1023/A:1007992709392}
}

@article{cazals2005estimating,
  author  = {Cazals, Fr{\'e}d{\'e}ric and Pouget, Marc},
  title   = {Estimating Differential Quantities Using Polynomial Fitting of Osculating Jets},
  journal = {Computer Aided Geometric Design},
  volume  = {22},
  number  = {2},
  pages   = {121--146},
  year    = {2005},
  doi     = {10.1016/j.cagd.2004.09.004}
}

@article{ahnert2007numerical,
  author  = {Ahnert, Karsten and Abel, Markus},
  title   = {Numerical Differentiation of Experimental Data: Local versus Global Methods},
  journal = {Computer Physics Communications},
  volume  = {177},
  number  = {10},
  pages   = {764--774},
  year    = {2007},
  doi     = {10.1016/j.cpc.2007.03.009}
}

@inproceedings{cohen2016group,
  author    = {Cohen, Taco S. and Welling, Max},
  title     = {Group Equivariant Convolutional Networks},
  booktitle = ICML,
  pages     = {2990--2999},
  year      = {2016}
}

@inproceedings{finzi2021emlp,
  author    = {Finzi, Marc and Welling, Max and Wilson, Andrew Gordon},
  title     = {A Practical Method for Constructing Equivariant Multilayer
               Perceptrons for Arbitrary Matrix Groups},
  booktitle = ICML,
  pages     = {3318--3328},
  year      = {2021}
}

@inproceedings{dangovski2022equivariant,
  author    = {Dangovski, Rumen and Jing, Li and Loh, Charlotte and
               Han, Seungwook and Srivastava, Akash and Cheung, Brian and
               Agrawal, Pulkit and Solja{\v c}i{\'c}, Marin},
  title     = {Equivariant Self-Supervised Learning:
               Encouraging Equivariance in Representations},
  booktitle = ICLR,
  year      = {2022},
  url       = {https://openreview.net/forum?id=gKLAAfiytI}
}

@inproceedings{long2018pdenet,
  author    = {Long, Zichao and Lu, Yiping and Ma, Xianzhong and Dong, Bin},
  title     = {{PDE}-Net: Learning {PDE}s from Data},
  booktitle = ICML,
  volume    = {80},
  series    = {Proceedings of Machine Learning Research},
  pages     = {3208--3216},
  year      = {2018},
  publisher = {PMLR}
}

@article{barsinai2019discretizations,
  author  = {Bar-Sinai, Yohai and Hoyer, Stephan and Hickey, Jason and
             Brenner, Michael P.},
  title   = {Learning Data-Driven Discretizations for Partial Differential
             Equations},
  journal = {Proceedings of the National Academy of Sciences},
  volume  = {116},
  number  = {31},
  pages   = {15344--15349},
  year    = {2019},
  doi     = {10.1073/pnas.1814058116}
}

@article{fornberg1988generation,
  author  = {Fornberg, Bengt},
  title   = {Generation of Finite Difference Formulas on Arbitrarily Spaced Grids},
  journal = {Mathematics of Computation},
  volume  = {51},
  number  = {184},
  pages   = {699--706},
  year    = {1988},
  doi     = {10.1090/S0025-5718-1988-0935077-0}
}

@inproceedings{latecki2000shape,
  title     = {Shape Descriptors for Non-Rigid Shapes with a Single Closed Contour},
  author    = {Latecki, Longin Jan and Lak{\"a}mper, Rolf and Eckhardt, Ulrich},
  booktitle = {Proceedings of the IEEE Conference on Computer Vision and Pattern Recognition},
  pages     = {424--429},
  year      = {2000},
  doi       = {10.1109/CVPR.2000.855850}
}

@article{Starepravo2026,
  author  = {Starepravo, Lucas Gerken and
             Fourtakas, Georgios and
             Lind, Steven and
             Harish, Ajay B. and
             Tang, Tianning and
             King, Jack R. C.},
  title   = {Learning Mesh-Free Discrete Differential
             Operators with Self-Supervised Graph
             Neural Networks},
  journal = {Computer Methods in Applied Mechanics
             and Engineering},
  volume  = {463},
  pages   = {119388},
  year    = {2027},
  doi     = {10.1016/j.cma.2026.119388}
}

@article{VK2022,
  author  = {Velich, Roy and Kimmel, Ron},
  title   = {{Deep Signatures}---Learning Invariants of Planar Curves},
  journal = {arXiv preprint arXiv:2202.05922},
  year    = {2022},
  doi     = {10.48550/arXiv.2202.05922},
  url     = {https://arxiv.org/abs/2202.05922v1}
}

@article{Pang2024NeuralLaplacian,
  author  = {Pang, Bo and Zheng, Zhongtian and
             Li, Yilong and Wang, Guoping and
             Wang, Peng-Shuai},
  title   = {Neural Laplacian Operator for {3D} Point Clouds},
  journal = {ACM Transactions on Graphics},
  volume  = {43},
  number  = {6},
  articleno = {239},
  pages   = {1--14},
  year    = {2024},
  doi     = {10.1145/3687901}
}

@article{Boutin2000,
  author  = {Mireille Boutin},
  title   = {Numerically Invariant Signature Curves},
  journal = {International Journal of Computer Vision},
  volume  = {40},
  number  = {3},
  pages   = {235--248},
  year    = {2000},
  doi     = {10.1023/A:1008139427340}
}

@article{HoffOlver2013,
  author  = {Daniel J. Hoff and Peter J. Olver},
  title   = {Extensions of Invariant Signatures for Object Recognition},
  journal = {Journal of Mathematical Imaging and Vision},
  volume  = {45},
  number  = {2},
  pages   = {176--185},
  year    = {2013},
  doi     = {10.1007/s10851-012-0358-7}
}

@article{FelsOlver1999,
  author  = {Mark E. Fels and Peter J. Olver},
    title = {Moving Coframes: {II}. Regularization and Theoretical Foundations},
  journal = {Acta Applicandae Mathematicae},
  volume  = {55},
  number  = {2},
  pages   = {127--208},
  year    = {1999},
  doi     = {10.1023/A:1006195823000}
}

@inproceedings{Vaswani2017,
  author = {Ashish Vaswani and Noam Shazeer and
            Niki Parmar and Jakob Uszkoreit and
            Llion Jones and Aidan N. Gomez and
            Lukasz Kaiser and Illia Polosukhin},
  title = {Attention Is All You Need},
  booktitle = {Advances in Neural Information Processing Systems},
  volume = {30},
  pages = {5998--6008},
  year = {2017}
}

@article{LiuNocedal1989,
  author = {Dong C. Liu and Jorge Nocedal},
  title = {On the Limited Memory {BFGS} Method
           for Large Scale Optimization},
  journal = {Mathematical Programming},
  volume = {45},
  number = {1--3},
  pages = {503--528},
  year = {1989},
  doi = {10.1007/BF01589116}
}

@article{SavitzkyGolay1964,
  author = {Abraham Savitzky and M. J. E. Golay},
  title = {Smoothing and Differentiation of Data
           by Simplified Least Squares Procedures},
  journal = {Analytical Chemistry},
  volume = {36},
  number = {8},
  pages = {1627--1639},
  year = {1964},
  doi = {10.1021/ac60214a047}
}

@article{BrucksteinKLP1992,
  author  = {Alfred M. Bruckstein and Nir Katzir
             and Michael Lindenbaum and Moshe Porat},
  title   = {Similarity-Invariant Signatures for
             Partially Occluded Planar Shapes},
  journal = {International Journal of Computer Vision},
  volume  = {7},
  number  = {3},
  pages   = {271--285},
  year    = {1992},
  doi     = {10.1007/BF00126396}
}

@article{BrucksteinHNR1993,
  author  = {Alfred M. Bruckstein and Robert J. Holt
             and Arun N. Netravali and Thomas J. Richardson},
  title   = {Invariant Signatures for Planar Shape
             Recognition under Partial Occlusion},
  journal = {CVGIP: Image Understanding},
  volume  = {58},
  number  = {1},
  pages   = {49--65},
  year    = {1993},
  doi     = {10.1006/ciun.1993.1031}
}

@article{BrucksteinRW1997,
  author  = {Alfred M. Bruckstein and Ehud Rivlin
             and Isaac Weiss},
  title   = {Scale Space Semi-Local Invariants},
  journal = {Image and Vision Computing},
  volume  = {15},
  number  = {5},
  pages   = {335--344},
  year    = {1997},
  doi     = {10.1016/S0262-8856(96)01140-7}
}

@article{WorringSmeulders1993,
  author  = {Marcel Worring and Arnold W. M. Smeulders},
  title   = {Digital Curvature Estimation},
  journal = {CVGIP: Image Understanding},
  volume  = {58},
  number  = {3},
  pages   = {366--382},
  year    = {1993},
  doi     = {10.1006/ciun.1993.1048}
}

@article{Chartrand2011,
  author  = {Rick Chartrand},
  title   = {Numerical Differentiation of Noisy,
             Nonsmooth Data},
  journal = {ISRN Applied Mathematics},
  volume  = {2011},
  pages   = {164564},
  year    = {2011},
  doi     = {10.5402/2011/164564}
}

@article{SmirnovSolomon2021,
  author  = {Dmitriy Smirnov and Justin Solomon},
  title   = {{HodgeNet}: Learning Spectral Geometry
             on Triangle Meshes},
  journal = {ACM Transactions on Graphics},
  volume  = {40},
  number  = {4},
  pages   = {166:1--166:11},
  year    = {2021},
  doi     = {10.1145/3450626.3459797}
}

@article{Manay2006,
  author  = {Siddharth Manay and Daniel Cremers
             and Byung-Woo Hong and Anthony J. Yezzi Jr.
             and Stefano Soatto},
  title   = {Integral Invariants for Shape Matching},
  journal = {IEEE Transactions on Pattern Analysis
             and Machine Intelligence},
  volume  = {28},
  number  = {10},
  pages   = {1602--1618},
  year    = {2006},
  doi     = {10.1109/TPAMI.2006.208}
}

@inproceedings{Hadsell2006,
  author    = {Raia Hadsell and Sumit Chopra
               and Yann LeCun},
  title     = {Dimensionality Reduction by Learning
               an Invariant Mapping},
  booktitle = {Proceedings of the IEEE Conference
               on Computer Vision and Pattern Recognition},
  volume    = {2},
  pages     = {1735--1742},
  year      = {2006},
  doi       = {10.1109/CVPR.2006.100}
}

@article{Olver2001,
  author  = {Peter J. Olver},
  title   = {Joint Invariant Signatures},
  journal = {Foundations of Computational Mathematics},
  volume  = {1},
  number  = {1},
  pages   = {3--67},
  year    = {2001},
  doi     = {10.1007/s10208001001}
}

@inproceedings{zhou2024pairingnet,
  title     = {PairingNet: A Learning-Based Pair-Searching
               and -Matching Network for Image Fragments},
  author    = {Zhou, Rixin and Xia, Ding and Zhang, Yi
               and Pang, Honglin and Yang, Xi
               and Li, Chuntao},
  booktitle = {European Conference on Computer Vision},
  pages     = {234--251},
  year      = {2024}
}

@article{brouillette2026,
  title   = {An Invariant Tangent-Angle Descriptor and a
             Band {U-Net} for {2D} Fragment Adjacency
             Prediction},
  author  = {Brouillette, Guillaume and Goupil, Alain
             and Paris{\'e}, Pierre-Olivier
             and Tour{\'e}, Fadel},
  journal = {arXiv preprint arXiv:2610.09459},
  year    = {2026}
}
}
\clearpage








\appendix

\renewcommand{\thesection}{S\arabic{section}}

\twocolumn[
    {\centering
    \Large\bfseries Supplementary Material\par
    \vspace{1em}}
]

\raggedbottom

\noindent\textbf{Overview.}
This supplementary material provides the theoretical proof and implementation details supporting the main paper, together with extended evaluations of analytical accuracy, geometric consistency, unseen-field differentiation, and robustness to coordinate noise. We further report detailed MPEG-7 matching and completion results, ablations of the self-supervised training objective, and transfer to real-world fragment adjacency retrieval. These experiments provide additional evidence for the behavior, generalization, and limitations of the learned differential operators.

Sections~S1--S3 cover degeneracy handling, theoretical 
justification, and implementation details. 
Sections~S4--S6 provide additional analytical, unseen-field, 
and noise evaluations, while Sections~S7--S9 report MPEG-7 
results, training ablations, and real-fragment retrieval.

\medskip

\section{Handling Degenerate Configurations}
\label{sec:supp_degeneracy}

As discussed in Section~3.1 of the main paper, similarity and equi-affine invariant arc-length densities vanish at points of zero Euclidean curvature, making numerical differentiation ill-conditioned when these densities appear in denominators. 
For the classical finite-difference and polynomial
estimators in similarity and equi-affine geometry,
estimated invariant arc-length density magnitudes
are floored at 20\% of their per-curve median
wherever density-based normalization is required.

No samples are discarded on the basis of estimated curvature or density. This avoids estimator-dependent sample selection and preserves the neighborhood structure under successive operator applications. All samples remain included in the reported evaluations.

\section{Proof of Proposition 1}
\label{sec:supp_proposition}

We prove Proposition~1 of the main paper. Let $\gamma$ be an admissible regular curve with $\rho_G[\gamma](t)>0$, and let $U_G[\gamma](t)$ be a tangent-valued, $G$-equivariant vector field.

Since $U_G[\gamma](t)$ is tangent to $\gamma$, there exists a scalar $\lambda_G[\gamma](t)$ such that
\[
U_G[\gamma](t)
=
\lambda_G[\gamma](t)\gamma'(t).
\]
Using $v_G[\gamma]=\gamma'/\rho_G[\gamma]$, we obtain
\[
U_G[\gamma](t)
=
a_G[\gamma](t)v_G[\gamma](t),
\qquad \\
a_G[\gamma](t)
=
\lambda_G[\gamma](t)\rho_G[\gamma](t).
\]
The scalar $a_G[\gamma](t)$ is unique because
$v_G[\gamma](t)\neq 0$.

For any $g\in G$, equivariance gives
\[
\begin{aligned}
U_G[g\cdot\gamma](t)
&=A_g U_G[\gamma](t)\\
&=a_G[\gamma](t)A_gv_G[\gamma](t)\\
&=a_G[\gamma](t)v_G[g\cdot\gamma](t).
\end{aligned}
\]
By uniqueness,
\[
a_G[g\cdot\gamma](t)
=
a_G[\gamma](t),
\]
establishing that $a_G$ is $G$-invariant.
\hfill$\square$

\section{Implementation Details}
\label{sec:supp_implementation}

\subsection{Training Data and Sampling}
\label{sec:supp_training_data}

\paragraph{Curve extraction.}
Following Section~4.1 of the main paper, training curves are extracted from level sets of Gaussian-smoothed grayscale images. We use Gaussian scales
$\sigma\in\{2,4,8,16,32\}$ and contour levels $\{0.2,0.5,0.8\}$. Closed contours containing between $500$ and
$6000$ points undergo six iterations of periodic Savitzky--Golay smoothing with window length $99$ and polynomial degree $2$.

We retain the longest eligible contour satisfying the following geometric criteria: maximum absolute Euclidean curvature at most $50$, at most $3\%$ of samples with $|\kappa_E|<10^{-3}$, and standard deviation of equi-affine curvature at least $0.05$.
These criteria do not require nonvanishing curvature throughout the curve.

\paragraph{Nonuniform sampling.}
For each training tuple, we randomly select a source curve and a target point. Nonuniform sampling distributions are constructed as mixtures of $50$ Gaussian components with randomized locations and widths along the cyclic curve.
Approximately $30\%$ of the source points are sampled, with the target explicitly included. Ordered neighborhoods are extracted around the target. Original and transformed curves are sampled independently, so corresponding neighborhoods
generally contain different surrounding points.

\paragraph{Training tuples.}
Anchor and positive neighborhoods are obtained from the same curve under a known geometric transformation, retaining corresponding targets. We additionally sample $m=3$ negative
neighborhoods from curves different from the anchor's source, using independent nonuniform distributions.

Source curves are centered by subtracting their centroids. Each neighborhood is subsequently centered at its target and independently relocated using a uniformly random direction and a radial displacement drawn uniformly from $[0,1]$.
Training uses only sampled coordinates and known transformations, without analytical derivative labels or curve-parameter values.

\subsection{Training Transformations}
\label{sec:supp_transformations}

The following geometric transformations are used during training. Separate coefficient predictors are trained for Euclidean, similarity, and equi-affine geometries.

For Euclidean transformations, rotation angles are sampled uniformly from $[0,2\pi)$.

For similarity transformations, rotation angles are sampled uniformly from $[0,2\pi)$, independently of isotropic scale factors sampled uniformly from $[0.5,1.5]$.

For equi-affine transformations, we generate unit-determinant matrices of the form
\[
A=
\begin{pmatrix}
1&0\\ a&1
\end{pmatrix}
\begin{pmatrix}
1&b\\ 0&1
\end{pmatrix},
\]
where $a$ and $b$ are independently sampled, each as the product of two independent uniform random variables on $[0,3]$ and $[0,1]$, respectively. Matrices are accepted when their
condition numbers lie in $(1.1,3)$ and both eigenvalues are positive. By construction, $\det A=1$, so area is preserved.

Transformations are applied to the source curves before independently sampling corresponding neighborhoods. Independent neighborhood relocations introduce additional translation variation during training.

\subsection{Network Architecture and Optimization}
\label{sec:supp_architecture}

For each transformation group, we train a separate coefficient predictor based on a single-layer Transformer encoder with embedding dimension $32$, four attention heads, feedforward dimension $64$, Tanh activation, and zero dropout.
Each sampled point is embedded into the feature space, and center-relative sinusoidal positional encodings represent its ordering within the neighborhood. A shared linear output head predicts one coefficient per sample. Padding masks support
different neighborhood cardinalities. The operator coefficients are scaled by the number of active neighborhood samples, as defined in Section~3.2 of the main paper.

Training minimizes the self-supervised objective of Section~3.3 of the main paper, with contrastive margin $\mu=1$, positive-loss weight $\beta=0.8$, and $m=3$ negative neighborhoods. Optimization uses L-BFGS with initial learning
rate $1$ and strong-Wolfe line search. The trained parameters remain fixed throughout all evaluations.

\subsection{Baseline Implementations}
\label{sec:supp_baselines}

\paragraph{Classical differentiation.}
We implement seven-point interpolatory finite differences (FD7) and local polynomial regression of degrees $2$, $3$, and $4$ (Poly2--Poly4). All polynomial fits use cumulative Euclidean chord-length coordinates, centered at the target
and normalized by the maximum absolute offset for numerical conditioning. FD7 likewise uses observed chord-length offsets. Neither sample indices nor exact invariant arc-length coordinates are used.

Similarity and equi-affine differentiation use invariant arc-length densities estimated from the corresponding numerical derivatives. Higher-order derivatives are obtained either
directly from local interpolatory or polynomial jets through the chain rule (D), or by successive application of a first-order differentiation matrix (C). Composed polynomial estimators use $W=15$, giving effective supports of $15$, $29$,
and $43$ points across the first three derivative orders. FD7 uses $W=7$. We additionally evaluate direct polynomial fits
with matched effective supports and direct Poly4 with $W=25$ for MPEG-7 partial-contour matching.

\paragraph{Deep Signatures.}
For the MPEG-7 experiment, we reproduce
Deep Signatures~\cite{VK2022} using the authors' public implementation (commit \texttt{48f05d3}) and training data, with NumPy compatibility adjustments.

The curvature network uses the seven-point configuration.
For both curvature and invariant arc length, checkpoints
are selected based on validation performance, without
using MPEG-7 test results for checkpoint selection.

Following the original preprocessing, contours are scaled to a median gallery perimeter of $540$, resampled at spacing $0.64$, and smoothed with six passes of a Savitzky--Golay filter (window $99$, degree $2$).
Predicted curvature and invariant arc length are interpolated to the contour samples to construct the signature $\kappa(s)$.
For reversed traversal, the query signature is recomputed on the reversed contour.

The resulting signatures are evaluated using the same
downstream subarc matching and registration procedure
as the other methods.

\section{Additional Analytical Accuracy and Geometric Characterization}
\label{sec:supp_analytical}

\subsection{Extended Comparisons with Classical Estimators}
\label{sec:supp_classical_accuracy}

We provide the complete clean analytical-reference
comparisons underlying Section~4.2 of the main paper.
Tables~\ref{tab:supp_classical_D1}--
\ref{tab:supp_classical_D3} report median
[90th percentile] per-curve NRMSE (\%) at $N=526$
on the same nonuniformly sampled periodic
quintic-spline and Fourier curves. The classical baselines and
their direct (D) and composed (C) variants are
described in Section~\ref{sec:supp_baselines}.
These results characterize clean-data accuracy;
robustness to coordinate noise is evaluated
separately.

The Poly4-15 comparison summarized in Section~4.2
of the main paper uses the direct variant (Poly4-D).
The composed variant (Poly4-C), which repeatedly
applies a first-order polynomial stencil with $W=15$,
is also reported in Tables~\ref{tab:supp_classical_D2}
and~\ref{tab:supp_classical_D3}.
On clean curves, Poly4-C achieves lower median errors
than Ours in $9/12$ second-order and $7/12$
third-order settings, including all Euclidean
third-order cases. Thus, the clean-data results
do not establish uniform superiority over composed
polynomial differentiation; noise robustness is
examined separately in Section~\ref{sec:supp_noise}.

\begin{table*}[t]
\centering
\caption{Clean analytical-reference comparison for $D_G^1\gamma$ at $N=526$. Entries are median [90th percentile] per-curve NRMSE (\%, lower is better). The direct (-D) and composed (-C) variants are described in Section~\ref{sec:supp_baselines}. FD7 uses $W=7$, polynomial methods use $W=15$ unless labeled Poly4-25. The methods are arranged in two blocks for readability; bold identifies the smallest median across both blocks for a given curve.}
\label{tab:supp_classical_D1}
\begingroup
\footnotesize
\setlength{\tabcolsep}{3pt}
\renewcommand{\arraystretch}{1.08}
\begin{tabular*}{\textwidth}{@{}ll@{\extracolsep{\fill}}cccc@{}}
\toprule
\multicolumn{6}{@{}l}{\emph{Learned and finite-difference methods}} \\
\midrule
Geometry & Curves & Ours & FD7-D & FD7-C & Poly2-C \\
\midrule
\multirow{4}{*}{\textit{Euclidean}} & Quintic & $0.00512\,[0.00776]$ & $\mathbf{3.8\cdot10^{-7}}\,[5.8\cdot10^{-7}]$ & $\mathbf{3.8\cdot10^{-7}}\,[5.8\cdot10^{-7}]$ & $0.0791\,[0.12]$ \\
 & Fourier $K=3$ & $0.0019\,[0.00301]$ & $\mathbf{3.7\cdot10^{-10}}\,[1.2\cdot10^{-9}]$ & $\mathbf{3.7\cdot10^{-10}}\,[1.2\cdot10^{-9}]$ & $0.0273\,[0.0458]$ \\
 & Fourier $K=8$ & $0.00516\,[0.00589]$ & $\mathbf{1.6\cdot10^{-8}}\,[2.2\cdot10^{-8}]$ & $\mathbf{1.6\cdot10^{-8}}\,[2.2\cdot10^{-8}]$ & $0.0821\,[0.0929]$ \\
 & Fourier $K=12$ & $0.00805\,[0.00902]$ & $\mathbf{8.9\cdot10^{-8}}\,[1.3\cdot10^{-7}]$ & $\mathbf{8.9\cdot10^{-8}}\,[1.3\cdot10^{-7}]$ & $0.125\,[0.141]$ \\
\addlinespace[2pt]
\multirow{4}{*}{\textit{Similarity}} & Quintic & $0.0488\,[0.0834]$ & $\mathbf{2.2\cdot10^{-5}}\,[4.6\cdot10^{-5}]$ & $\mathbf{2.2\cdot10^{-5}}\,[4.6\cdot10^{-5}]$ & $0.604\,[0.981]$ \\
 & Fourier $K=3$ & $0.00487\,[0.00735]$ & $\mathbf{5.2\cdot10^{-10}}\,[1.1\cdot10^{-9}]$ & $\mathbf{5.2\cdot10^{-10}}\,[1.1\cdot10^{-9}]$ & $0.125\,[0.145]$ \\
 & Fourier $K=8$ & $0.0361\,[0.0439]$ & $\mathbf{2.9\cdot10^{-8}}\,[4.1\cdot10^{-8}]$ & $\mathbf{2.9\cdot10^{-8}}\,[4.1\cdot10^{-8}]$ & $0.454\,[0.538]$ \\
 & Fourier $K=12$ & $0.107\,[0.132]$ & $\mathbf{3.2\cdot10^{-7}}\,[5\cdot10^{-7}]$ & $\mathbf{3.2\cdot10^{-7}}\,[5\cdot10^{-7}]$ & $1.25\,[1.57]$ \\
\addlinespace[2pt]
\multirow{4}{*}{\textit{Equi-affine}} & Quintic & $0.0162\,[0.0278]$ & $\mathbf{6.9\cdot10^{-6}}\,[1.3\cdot10^{-5}]$ & $\mathbf{6.9\cdot10^{-6}}\,[1.3\cdot10^{-5}]$ & $0.191\,[0.308]$ \\
 & Fourier $K=3$ & $0.00239\,[0.00377]$ & $\mathbf{3.8\cdot10^{-10}}\,[1.1\cdot10^{-9}]$ & $\mathbf{3.8\cdot10^{-10}}\,[1.1\cdot10^{-9}]$ & $0.0481\,[0.0638]$ \\
 & Fourier $K=8$ & $0.0124\,[0.0154]$ & $\mathbf{1.7\cdot10^{-8}}\,[2.2\cdot10^{-8}]$ & $\mathbf{1.7\cdot10^{-8}}\,[2.2\cdot10^{-8}]$ & $0.152\,[0.185]$ \\
 & Fourier $K=12$ & $0.0343\,[0.0418]$ & $\mathbf{1.3\cdot10^{-7}}\,[1.7\cdot10^{-7}]$ & $\mathbf{1.3\cdot10^{-7}}\,[1.7\cdot10^{-7}]$ & $0.378\,[0.459]$ \\
\addlinespace[5pt]
\multicolumn{6}{@{}l}{\emph{Polynomial methods}} \\
\midrule
Geometry & Curves & Poly3-C & Poly4-C & Poly4-D & Poly4-25 \\
\midrule
\multirow{4}{*}{\textit{Euclidean}} & Quintic & $0.00116\,[0.00196]$ & $0.00114\,[0.00193]$ & $0.00114\,[0.00193]$ & $0.00857\,[0.0145]$ \\
 & Fourier $K=3$ & $8\cdot10^{-5}\,[1.6\cdot10^{-4}]$ & $6.9\cdot10^{-5}\,[1.4\cdot10^{-4}]$ & $6.9\cdot10^{-5}\,[1.4\cdot10^{-4}]$ & $5.5\cdot10^{-4}\,[0.00111]$ \\
 & Fourier $K=8$ & $8.2\cdot10^{-4}\,[0.00109]$ & $8\cdot10^{-4}\,[0.00107]$ & $8\cdot10^{-4}\,[0.00107]$ & $0.00619\,[0.00826]$ \\
 & Fourier $K=12$ & $0.00262\,[0.00332]$ & $0.00259\,[0.00329]$ & $0.00259\,[0.00329]$ & $0.0193\,[0.0243]$ \\
\addlinespace[2pt]
\multirow{4}{*}{\textit{Similarity}} & Quintic & $0.575\,[0.945]$ & $0.01\,[0.0165]$ & $0.01\,[0.0165]$ & $0.0656\,[0.107]$ \\
 & Fourier $K=3$ & $0.0734\,[0.0866]$ & $1.4\cdot10^{-4}\,[2.1\cdot10^{-4}]$ & $1.4\cdot10^{-4}\,[2.1\cdot10^{-4}]$ & $0.00113\,[0.0017]$ \\
 & Fourier $K=8$ & $0.417\,[0.503]$ & $0.00398\,[0.00485]$ & $0.00398\,[0.00485]$ & $0.0317\,[0.0384]$ \\
 & Fourier $K=12$ & $1.22\,[1.54]$ & $0.0231\,[0.0328]$ & $0.0231\,[0.0328]$ & $0.178\,[0.251]$ \\
\addlinespace[2pt]
\multirow{4}{*}{\textit{Equi-affine}} & Quintic & $0.172\,[0.283]$ & $0.00334\,[0.00527]$ & $0.00334\,[0.00527]$ & $0.0222\,[0.0351]$ \\
 & Fourier $K=3$ & $0.0265\,[0.0342]$ & $8\cdot10^{-5}\,[1.5\cdot10^{-4}]$ & $8\cdot10^{-5}\,[1.5\cdot10^{-4}]$ & $6.5\cdot10^{-4}\,[0.00117]$ \\
 & Fourier $K=8$ & $0.131\,[0.158]$ & $0.00139\,[0.00196]$ & $0.00139\,[0.00196]$ & $0.011\,[0.0154]$ \\
 & Fourier $K=12$ & $0.357\,[0.436]$ & $0.00736\,[0.0095]$ & $0.00736\,[0.0095]$ & $0.0565\,[0.0728]$ \\
\bottomrule
\end{tabular*}
\endgroup
\end{table*}

\begin{table*}[t]
\centering
\caption{Clean analytical-reference comparison for $D_G^2\gamma$ at $N=526$. Entries are median [90th percentile] per-curve NRMSE (\%, lower is better). The direct (-D) and composed (-C) variants are described in Section~\ref{sec:supp_baselines}. FD7 uses $W=7$, polynomial methods use $W=15$ unless labeled Poly4-25. The methods are arranged in two blocks for readability; bold identifies the smallest median across both blocks for a given curve.}
\label{tab:supp_classical_D2}
\begingroup
\footnotesize
\setlength{\tabcolsep}{3pt}
\renewcommand{\arraystretch}{1.08}
\begin{tabular*}{\textwidth}{@{}ll@{\extracolsep{\fill}}cccc@{}}
\toprule
\multicolumn{6}{@{}l}{\emph{Learned and finite-difference methods}} \\
\midrule
Geometry & Curves & Ours & FD7-D & FD7-C & Poly2-C \\
\midrule
\multirow{4}{*}{\textit{Euclidean}} & Quintic & $0.0853\,[0.135]$ & $\mathbf{1.9\cdot10^{-5}}\,[2.7\cdot10^{-5}]$ & $8.1\cdot10^{-5}\,[1.3\cdot10^{-4}]$ & $1.28\,[2.03]$ \\
 & Fourier $K=3$ & $0.0112\,[0.0196]$ & $\mathbf{6.2\cdot10^{-10}}\,[2.1\cdot10^{-9}]$ & $5\cdot10^{-9}\,[2\cdot10^{-8}]$ & $0.175\,[0.306]$ \\
 & Fourier $K=8$ & $0.0695\,[0.0812]$ & $\mathbf{2.8\cdot10^{-8}}\,[4.2\cdot10^{-8}]$ & $3.3\cdot10^{-7}\,[5\cdot10^{-7}]$ & $1.06\,[1.26]$ \\
 & Fourier $K=12$ & $0.159\,[0.183]$ & $\mathbf{2.3\cdot10^{-7}}\,[3.4\cdot10^{-7}]$ & $2.3\cdot10^{-6}\,[3.7\cdot10^{-6}]$ & $2.34\,[2.72]$ \\
\addlinespace[2pt]
\multirow{4}{*}{\textit{Similarity}} & Quintic & $0.139\,[0.205]$ & $0.0201\,[0.0317]$ & $\mathbf{0.0131}\,[0.0206]$ & $10.5\,[15.4]$ \\
 & Fourier $K=3$ & $0.00723\,[0.0109]$ & $1.2\cdot10^{-5}\,[2.1\cdot10^{-5}]$ & $\mathbf{3.5\cdot10^{-8}}\,[6.1\cdot10^{-8}]$ & $0.446\,[0.614]$ \\
 & Fourier $K=8$ & $0.0689\,[0.0965]$ & $4.8\cdot10^{-4}\,[5.8\cdot10^{-4}]$ & $\mathbf{2\cdot10^{-5}}\,[4\cdot10^{-5}]$ & $7.16\,[8.49]$ \\
 & Fourier $K=12$ & $0.213\,[0.323]$ & $0.00242\,[0.00311]$ & $\mathbf{4.8\cdot10^{-4}}\,[0.00144]$ & $20.1\,[26.7]$ \\
\addlinespace[2pt]
\multirow{4}{*}{\textit{Equi-affine}} & Quintic & $0.295\,[0.478]$ & $0.00735\,[0.011]$ & $\mathbf{0.00461}\,[0.00688]$ & $3.6\,[5.68]$ \\
 & Fourier $K=3$ & $0.00629\,[0.00883]$ & $4.7\cdot10^{-6}\,[1.1\cdot10^{-5}]$ & $\mathbf{1.1\cdot10^{-8}}\,[1.5\cdot10^{-8}]$ & $0.119\,[0.164]$ \\
 & Fourier $K=8$ & $0.168\,[0.208]$ & $1.8\cdot10^{-4}\,[2.7\cdot10^{-4}]$ & $\mathbf{4.7\cdot10^{-6}}\,[9\cdot10^{-6}]$ & $2.19\,[2.72]$ \\
 & Fourier $K=12$ & $0.703\,[0.905]$ & $0.00131\,[0.00163]$ & $\mathbf{1\cdot10^{-4}}\,[3.1\cdot10^{-4}]$ & $8.5\,[10.9]$ \\
\addlinespace[5pt]
\multicolumn{6}{@{}l}{\emph{Polynomial methods}} \\
\midrule
Geometry & Curves & Poly3-C & Poly4-C & Poly4-D & Poly4-25 \\
\midrule
\multirow{4}{*}{\textit{Euclidean}} & Quintic & $0.0269\,[0.0462]$ & $0.0265\,[0.0456]$ & $0.0083\,[0.0141]$ & $0.0547\,[0.093]$ \\
 & Fourier $K=3$ & $6.6\cdot10^{-4}\,[0.00162]$ & $5.9\cdot10^{-4}\,[0.0015]$ & $1.5\cdot10^{-4}\,[3.4\cdot10^{-4}]$ & $0.00119\,[0.00273]$ \\
 & Fourier $K=8$ & $0.014\,[0.0193]$ & $0.0138\,[0.0188]$ & $0.00345\,[0.00486]$ & $0.0276\,[0.0385]$ \\
 & Fourier $K=12$ & $0.0614\,[0.0798]$ & $0.0605\,[0.0789]$ & $0.0176\,[0.0226]$ & $0.135\,[0.172]$ \\
\addlinespace[2pt]
\multirow{4}{*}{\textit{Similarity}} & Quintic & $4.8\,[7.24]$ & $0.703\,[1.36]$ & $2.82\,[3.4]$ & $7.51\,[9.01]$ \\
 & Fourier $K=3$ & $0.215\,[0.275]$ & $0.00164\,[0.00328]$ & $0.182\,[0.211]$ & $0.513\,[0.593]$ \\
 & Fourier $K=8$ & $3.11\,[3.69]$ & $0.189\,[0.287]$ & $1.89\,[2.04]$ & $5.22\,[5.62]$ \\
 & Fourier $K=12$ & $9.52\,[13.4]$ & $1.42\,[2.65]$ & $4.59\,[5.72]$ & $12.4\,[15.6]$ \\
\addlinespace[2pt]
\multirow{4}{*}{\textit{Equi-affine}} & Quintic & $1.73\,[2.7]$ & $0.219\,[0.389]$ & $1.2\,[1.77]$ & $3.21\,[4.75]$ \\
 & Fourier $K=3$ & $0.0833\,[0.115]$ & $4.5\cdot10^{-4}\,[7.6\cdot10^{-4}]$ & $0.0653\,[0.0975]$ & $0.183\,[0.272]$ \\
 & Fourier $K=8$ & $1.05\,[1.3]$ & $0.0516\,[0.0757]$ & $0.752\,[0.906]$ & $2.06\,[2.47]$ \\
 & Fourier $K=12$ & $4.01\,[5.22]$ & $0.417\,[0.763]$ & $2.61\,[3.12]$ & $7\,[8.38]$ \\
\bottomrule
\end{tabular*}
\endgroup
\end{table*}

\begin{table*}[t]
\centering
\caption{Clean analytical-reference comparison for $D_G^3\gamma$ at $N=526$. Entries are median [90th percentile] per-curve NRMSE (\%, lower is better). The direct (-D) and composed (-C) variants are described in Section~\ref{sec:supp_baselines}. FD7 uses $W=7$, polynomial methods use $W=15$ unless labeled Poly4-25. The methods are arranged in two blocks for readability; bold identifies the smallest median across both blocks for a given curve.}
\label{tab:supp_classical_D3}
\begingroup
\footnotesize
\setlength{\tabcolsep}{3pt}
\renewcommand{\arraystretch}{1.08}
\begin{tabular*}{\textwidth}{@{}ll@{\extracolsep{\fill}}cccc@{}}
\toprule
\multicolumn{6}{@{}l}{\emph{Learned and finite-difference methods}} \\
\midrule
Geometry & Curves & Ours & FD7-D & FD7-C & Poly2-C \\
\midrule
\multirow{4}{*}{\textit{Euclidean}} & Quintic & $0.82\,[1.03]$ & $0.0132\,[0.0156]$ & $\mathbf{0.012}\,[0.0143]$ & $12.4\,[15.4]$ \\
 & Fourier $K=3$ & $0.0439\,[0.0761]$ & $1.5\cdot10^{-5}\,[4.2\cdot10^{-5}]$ & $\mathbf{6\cdot10^{-8}}\,[2.4\cdot10^{-7}]$ & $1.08\,[1.87]$ \\
 & Fourier $K=8$ & $0.497\,[0.608]$ & $4.5\cdot10^{-4}\,[6.1\cdot10^{-4}]$ & $\mathbf{4.5\cdot10^{-6}}\,[7.4\cdot10^{-6}]$ & $8.43\,[10.4]$ \\
 & Fourier $K=12$ & $1.38\,[1.59]$ & $0.00207\,[0.00281]$ & $\mathbf{3\cdot10^{-5}}\,[5\cdot10^{-5}]$ & $20.5\,[23.3]$ \\
\addlinespace[2pt]
\multirow{4}{*}{\textit{Similarity}} & Quintic & $2.05\,[2.58]$ & $\mathbf{0.27}\,[0.449]$ & $0.379\,[0.6]$ & $35.1\,[48]$ \\
 & Fourier $K=3$ & $0.0391\,[0.0584]$ & $2.3\cdot10^{-5}\,[3.7\cdot10^{-5}]$ & $\mathbf{2.6\cdot10^{-6}}\,[3.3\cdot10^{-6}]$ & $2.47\,[3.94]$ \\
 & Fourier $K=8$ & $0.469\,[0.587]$ & $6.1\cdot10^{-4}\,[9\cdot10^{-4}]$ & $\mathbf{2.6\cdot10^{-4}}\,[6.3\cdot10^{-4}]$ & $24.6\,[29.9]$ \\
 & Fourier $K=12$ & $1.38\,[2.05]$ & $\mathbf{0.00288}\,[0.00401]$ & $0.00662\,[0.0201]$ & $51.1\,[63.1]$ \\
\addlinespace[2pt]
\multirow{4}{*}{\textit{Equi-affine}} & Quintic & $3.17\,[3.96]$ & $\mathbf{0.263}\,[0.397]$ & $0.348\,[0.518]$ & $24.8\,[32.1]$ \\
 & Fourier $K=3$ & $0.0457\,[0.0762]$ & $9.3\cdot10^{-6}\,[1.7\cdot10^{-5}]$ & $\mathbf{1.2\cdot10^{-6}}\,[1.5\cdot10^{-6}]$ & $0.67\,[1.16]$ \\
 & Fourier $K=8$ & $1.35\,[1.63]$ & $4.7\cdot10^{-4}\,[6.4\cdot10^{-4}]$ & $\mathbf{1.3\cdot10^{-4}}\,[2.8\cdot10^{-4}]$ & $17.1\,[20.3]$ \\
 & Fourier $K=12$ & $3.45\,[4.9]$ & $0.00224\,[0.00295]$ & $\mathbf{0.00188}\,[0.00635]$ & $35.7\,[45.5]$ \\
\addlinespace[5pt]
\multicolumn{6}{@{}l}{\emph{Polynomial methods}} \\
\midrule
Geometry & Curves & Poly3-C & Poly4-C & Poly4-D & Poly4-25 \\
\midrule
\multirow{4}{*}{\textit{Euclidean}} & Quintic & $0.585\,[0.702]$ & $0.581\,[0.698]$ & $2.48\,[3.06]$ & $6.61\,[8.2]$ \\
 & Fourier $K=3$ & $0.00529\,[0.0145]$ & $0.005\,[0.0139]$ & $0.191\,[0.337]$ & $0.535\,[0.938]$ \\
 & Fourier $K=8$ & $0.146\,[0.199]$ & $0.143\,[0.194]$ & $1.59\,[1.98]$ & $4.34\,[5.4]$ \\
 & Fourier $K=12$ & $0.638\,[0.849]$ & $0.626\,[0.835]$ & $4.17\,[4.78]$ & $11.2\,[12.8]$ \\
\addlinespace[2pt]
\multirow{4}{*}{\textit{Similarity}} & Quintic & $13.6\,[21]$ & $6.1\,[10.5]$ & $5.5\,[6.96]$ & $12.5\,[15.7]$ \\
 & Fourier $K=3$ & $0.601\,[0.904]$ & $0.0172\,[0.0439]$ & $0.366\,[0.483]$ & $1.03\,[1.36]$ \\
 & Fourier $K=8$ & $7.34\,[9.5]$ & $1.52\,[2.44]$ & $2.57\,[3.21]$ & $7.1\,[8.77]$ \\
 & Fourier $K=12$ & $20.9\,[31.4]$ & $8.82\,[15.8]$ & $5.67\,[7.06]$ & $15.3\,[19.2]$ \\
\addlinespace[2pt]
\multirow{4}{*}{\textit{Equi-affine}} & Quintic & $9.73\,[12.6]$ & $4.47\,[6.13]$ & $4.65\,[5.45]$ & $10.5\,[12.3]$ \\
 & Fourier $K=3$ & $0.333\,[0.516]$ & $0.00502\,[0.0102]$ & $0.122\,[0.178]$ & $0.344\,[0.498]$ \\
 & Fourier $K=8$ & $5.14\,[6.38]$ & $0.84\,[1.31]$ & $2.14\,[2.6]$ & $5.93\,[7.18]$ \\
 & Fourier $K=12$ & $12.5\,[18.4]$ & $4\,[7.74]$ & $5.05\,[6.05]$ & $13.6\,[16.2]$ \\
\bottomrule
\end{tabular*}
\endgroup
\end{table*}

\paragraph{Effective-support-matched comparison.}
Table~\ref{tab:supp_support_matched} compares
the learned operator with direct degree-four
polynomial fits whose window sizes match the
nominal effective support at each derivative order.
These polynomial window sizes were not optimized
for accuracy. Thus, the comparison controls
stencil extent but does not represent an
optimally tuned polynomial baseline.

\begin{table*}[t]
\centering
\caption{Direct Poly4 versus Ours with matched effective supports on clean analytical curves ($N=526$). Entries are median [90th percentile] per-curve NRMSE (\%, lower is better). Poly4 uses $W=15/29/43$ for derivative orders $1/2/3$, respectively; Ours composes the same fixed $W=15$ operator. Bold marks the lower median within each pair.}
\label{tab:supp_support_matched}
\begingroup
\footnotesize
\setlength{\tabcolsep}{8pt}
\renewcommand{\arraystretch}{1.06}
\begin{tabular*}{\textwidth}{@{}lll@{\extracolsep{\fill}}cc@{}}
\toprule
Geometry & Curves & Order & Ours & Direct Poly4 (matched $W$) \\
\midrule
\multirow{12}{*}{\textit{Euclidean}} & \multirow{3}{*}{Quintic} & $D^1$ & $0.00512\,[0.00776]$ & $\mathbf{0.00114}\,[0.00193]$ \\
 &  & $D^2$ & $\mathbf{0.0853}\,[0.135]$ & $0.093\,[0.159]$ \\
 &  & $D^3$ & $\mathbf{0.82}\,[1.03]$ & $17.2\,[21.4]$ \\
\addlinespace[1pt]
 & \multirow{3}{*}{Fourier $K=3$} & $D^1$ & $0.0019\,[0.00301]$ & $\mathbf{6.9\cdot10^{-5}}\,[1.4\cdot10^{-4}]$ \\
 &  & $D^2$ & $0.0112\,[0.0196]$ & $\mathbf{0.002}\,[0.005]$ \\
 &  & $D^3$ & $\mathbf{0.0439}\,[0.0761]$ & $1.54\,[2.65]$ \\
\addlinespace[1pt]
 & \multirow{3}{*}{Fourier $K=8$} & $D^1$ & $0.00516\,[0.00589]$ & $\mathbf{8\cdot10^{-4}}\,[0.00107]$ \\
 &  & $D^2$ & $0.0695\,[0.0812]$ & $\mathbf{0.049}\,[0.069]$ \\
 &  & $D^3$ & $\mathbf{0.497}\,[0.608]$ & $11.7\,[14.4]$ \\
\addlinespace[1pt]
 & \multirow{3}{*}{Fourier $K=12$} & $D^1$ & $0.00805\,[0.00902]$ & $\mathbf{0.00259}\,[0.00329]$ \\
 &  & $D^2$ & $\mathbf{0.159}\,[0.183]$ & $0.237\,[0.302]$ \\
 &  & $D^3$ & $\mathbf{1.38}\,[1.59]$ & $28.2\,[32]$ \\
\midrule
\multirow{12}{*}{\textit{Similarity}} & \multirow{3}{*}{Quintic} & $D^1$ & $0.0488\,[0.0834]$ & $\mathbf{0.01}\,[0.0165]$ \\
 &  & $D^2$ & $\mathbf{0.139}\,[0.205]$ & $9.91\,[11.9]$ \\
 &  & $D^3$ & $\mathbf{2.05}\,[2.58]$ & $28.7\,[35.4]$ \\
\addlinespace[1pt]
 & \multirow{3}{*}{Fourier $K=3$} & $D^1$ & $0.00487\,[0.00735]$ & $\mathbf{1.4\cdot10^{-4}}\,[2.1\cdot10^{-4}]$ \\
 &  & $D^2$ & $\mathbf{0.00723}\,[0.0109]$ & $0.688\,[0.796]$ \\
 &  & $D^3$ & $\mathbf{0.0391}\,[0.0584]$ & $3\,[3.9]$ \\
\addlinespace[1pt]
 & \multirow{3}{*}{Fourier $K=8$} & $D^1$ & $0.0361\,[0.0439]$ & $\mathbf{0.00398}\,[0.00485]$ \\
 &  & $D^2$ & $\mathbf{0.0689}\,[0.0965]$ & $6.93\,[7.46]$ \\
 &  & $D^3$ & $\mathbf{0.469}\,[0.587]$ & $19.4\,[23.5]$ \\
\addlinespace[1pt]
 & \multirow{3}{*}{Fourier $K=12$} & $D^1$ & $0.107\,[0.132]$ & $\mathbf{0.0231}\,[0.0328]$ \\
 &  & $D^2$ & $\mathbf{0.213}\,[0.323]$ & $16.3\,[20.6]$ \\
 &  & $D^3$ & $\mathbf{1.38}\,[2.05]$ & $39.4\,[49.5]$ \\
\midrule
\multirow{12}{*}{\textit{Equi-affine}} & \multirow{3}{*}{Quintic} & $D^1$ & $0.0162\,[0.0278]$ & $\mathbf{0.00334}\,[0.00527]$ \\
 &  & $D^2$ & $\mathbf{0.295}\,[0.478]$ & $4.22\,[6.26]$ \\
 &  & $D^3$ & $\mathbf{3.17}\,[3.96]$ & $24.4\,[28.1]$ \\
\addlinespace[1pt]
 & \multirow{3}{*}{Fourier $K=3$} & $D^1$ & $0.00239\,[0.00377]$ & $\mathbf{8\cdot10^{-5}}\,[1.5\cdot10^{-4}]$ \\
 &  & $D^2$ & $\mathbf{0.00629}\,[0.00883]$ & $0.245\,[0.364]$ \\
 &  & $D^3$ & $\mathbf{0.0457}\,[0.0762]$ & $1\,[1.43]$ \\
\addlinespace[1pt]
 & \multirow{3}{*}{Fourier $K=8$} & $D^1$ & $0.0124\,[0.0154]$ & $\mathbf{0.00139}\,[0.00196]$ \\
 &  & $D^2$ & $\mathbf{0.168}\,[0.208]$ & $2.73\,[3.28]$ \\
 &  & $D^3$ & $\mathbf{1.35}\,[1.63]$ & $16.4\,[19.5]$ \\
\addlinespace[1pt]
 & \multirow{3}{*}{Fourier $K=12$} & $D^1$ & $0.0343\,[0.0418]$ & $\mathbf{0.00736}\,[0.0095]$ \\
 &  & $D^2$ & $\mathbf{0.703}\,[0.905]$ & $9.18\,[11]$ \\
 &  & $D^3$ & $\mathbf{3.45}\,[4.9]$ & $34.8\,[40.9]$ \\
\bottomrule
\end{tabular*}
\endgroup
\end{table*}

\subsection{Scale Transfer and Pointwise Geometric Consistency}
\label{sec:supp_scale_consistency}

We complement the geometric characterization in
Section~4.2 of the main paper by examining global
scale transfer, tangency, and residual pointwise
scale variation. The analysis includes the submitted
models and four additional independently trained
models for each geometry.

\paragraph{Global scale transfer.}
For each geometry, the signed calibration factor
$c_G^{\mathrm{val}}$ is estimated on curve-disjoint
validation data and fixed during testing, as
described in the main paper. For diagnostic
purposes only, we also compute the test-optimal
factor $c_G^{\mathrm{test}}$.
Table~\ref{tab:supp_scale_transfer} compares the two
factors across independent training runs.
All relative differences are below $10^{-3}\%$.
The test-optimal factors are not used for any
reported predictions.

\begin{table}[t]
\centering
\caption{Relative differences (\%) between
validation- and test-optimal global calibration
factors. Test-optimal factors are used only
for diagnostics.}
\label{tab:supp_scale_transfer}
\begingroup
\small
\setlength{\tabcolsep}{5pt}
\renewcommand{\arraystretch}{1.12}
\begin{tabular*}{\columnwidth}{
@{}l@{\extracolsep{\fill}}ccc@{}
}
\toprule
Model & Euclidean & Similarity & Equi-affine \\
\midrule
Main  & $5.0\cdot10^{-4}$ & $2.0\cdot10^{-4}$ & $5.0\cdot10^{-4}$ \\
Run 2 & $6.0\cdot10^{-4}$ & $7.4\cdot10^{-4}$ & $1.0\cdot10^{-4}$ \\
Run 3 & $2.8\cdot10^{-4}$ & $7.1\cdot10^{-4}$ & $3.6\cdot10^{-4}$ \\
Run 4 & $7.0\cdot10^{-5}$ & $2.0\cdot10^{-4}$ & $1.0\cdot10^{-4}$ \\
Run 5 & $3.3\cdot10^{-4}$ & $8.6\cdot10^{-4}$ & $4.4\cdot10^{-4}$ \\
\bottomrule
\end{tabular*}
\endgroup
\end{table}

\paragraph{Tangency and pointwise scale.}
We measure the normal component of the predicted
coordinate response relative to its magnitude.
To characterize residual scale variation after
global calibration, we define the signed pointwise
scale deviation
\begin{equation}
\varepsilon^{\mathrm{scale}}_{G,i}
=
100\left(
\frac{
\langle c_G^{\mathrm{val}}\widehat v_{G,i},
v_{G,i}\rangle
}{
\|v_{G,i}\|_2^2
}
-1
\right).
\label{eq:supp_pointwise_scale}
\end{equation}
A zero value indicates agreement in the
tangent-direction scale, independently of any
normal-component error.
Table~\ref{tab:supp_tangency_scale} reports
normal-component errors and absolute pointwise
scale deviations across independent training runs.

\begin{table}[t]
\centering
\caption{Tangency and pointwise scale consistency
across independent training runs.
Normal components are relative to the predicted
response magnitude. Entries report median [99th
percentile] (\%), with maximum normal components
shown separately. Scale deviations are absolute
values measured after global calibration. Normal-component statistics are pooled across
Euclidean, similarity, and equi-affine geometries
for each training run.}
\label{tab:supp_tangency_scale}
\begingroup
\scriptsize
\setlength{\tabcolsep}{2pt}
\renewcommand{\arraystretch}{1.15}
\begin{tabular*}{\columnwidth}{
@{}l@{\extracolsep{\fill}}cccc@{}
}
\toprule
& \multicolumn{2}{c}{Normal component (\%)}
& \multicolumn{2}{c}{Scale deviation (\%)}\\
\cmidrule(lr){2-3}\cmidrule(lr){4-5}
Model & Median [p99] & Max
& Similarity & Equi-affine\\
\midrule
Main
& $0.0028\,[0.018]$ & $0.034$
& $0.019\,[0.21]$ & $0.0055\,[0.071]$\\
Run 2
& $0.0037\,[0.023]$ & $0.044$
& $0.026\,[0.27]$ & $0.0074\,[0.095]$\\
Run 3
& $0.0032\,[0.021]$ & $0.041$
& $0.022\,[0.25]$ & $0.0063\,[0.084]$\\
Run 4
& $0.0022\,[0.015]$ & $0.029$
& $0.015\,[0.17]$ & $0.0043\,[0.058]$\\
Run 5
& $0.0026\,[0.017]$ & $0.032$
& $0.019\,[0.21]$ & $0.0053\,[0.067]$\\
\bottomrule
\end{tabular*}
\endgroup
\end{table}

The small normal components support approximate
tangency despite the absence of an explicit
tangency constraint during training.
The pointwise scale deviations also remain small
after applying a single global calibration factor.

\begin{figure}[t]
    \centering
    \includegraphics[width=\columnwidth]
        {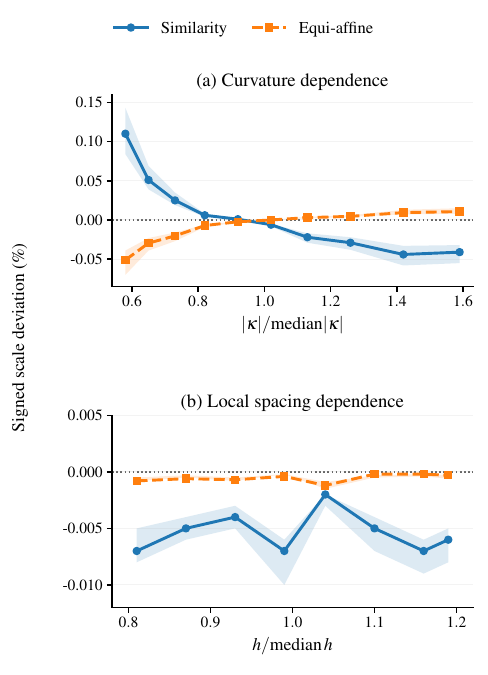}
    \caption{Pointwise scale consistency after
    global calibration. (a) Signed deviation versus
    normalized curvature magnitude. (b) Signed
    deviation versus normalized local spacing,
    shown on an expanded vertical scale.
    Lines show binned medians for the submitted
    models; shaded regions indicate the range
    of medians across four additional independently
    trained runs.}
    \label{fig:supp_scale_consistency}
\end{figure}

\paragraph{Dependence on local geometry and sampling.}
Figure~\ref{fig:supp_scale_consistency} examines
signed scale deviations as functions of normalized
curvature magnitude and local sample spacing
in similarity and equi-affine geometry.

A small systematic curvature dependence is visible
in both geometries. For the submitted models,
binned median deviations range from approximately
$+0.110\%$ to $-0.041\%$ in similarity geometry,
and from $-0.051\%$ to $+0.011\%$ in equi-affine
geometry. In contrast, variation across normalized
local spacing is substantially smaller.
The independent runs exhibit similar behavior.

Together, these results support the empirical
agreement with canonical invariant differentiation
after a single global calibration, with small
residual pointwise variations. They do not establish
exact constant-scale identifiability, which is not
guaranteed by the self-supervised objective.

\section{Unseen Scalar Fields and Stencil Consistency}
\label{sec:supp_unseen_fields}

We complement the unseen-field experiments of Section~4.4
of the main paper by examining the consistency and
amplification of the learned discrete stencils, and by
decomposing their first-order differentiation errors.

\paragraph{Evaluation setting.}
We use the same four held-out scalar fields and sampling
resolutions as in the main paper: the bilinear field
$f(x,y)=xy$, an asymmetric eighth-degree polynomial in
$(x,y)$, and two intrinsic oscillatory fields
$f_m(s_G)=\sin(2\pi m s_G/\ell_G+\phi)$, with
$m\in\{4,8\}$. Here $s_G$ is the invariant arc-length
coordinate and $\ell_G$ is the total invariant length.
For each geometry, the coefficient matrix is constructed
from the sampled curve at
$N\in\{128,256,526,1024,2048\}$ and held fixed for
successive applications. Figure~5 of the main paper
reports the aggregate unseen-field errors; the analysis
below examines their numerical origins.

\paragraph{Stencil moments.}
For a fixed sampled curve $C$, write
$L_G:=L_{\theta_G}(C)$ for the frozen, globally
validation-calibrated discrete operator, and let
$w_{ij}$ denote its matrix entries. Let
$\delta_{ij}$ be the signed invariant arc-length
offset from point $i$ to sample $j$, locally unwrapped
in the cyclic order for closed curves. We define
\begin{equation}
M_{r,i}=\sum_j w_{ij}\delta_{ij}^{\,r},
\qquad
A_{3,i}=\sum_j |w_{ij}|\,|\delta_{ij}|^3.
\label{eq:supp_stencil_moments}
\end{equation}
Since $L_G\mathbf{1}=0$ by construction, a Taylor
expansion for a smooth sampled field gives
\begin{equation}
\begin{aligned}
(L_Gf)_i-f_s(s_i)
={}&(M_{1,i}-1)f_s(s_i)\\
&+\frac{M_{2,i}}{2}f_{ss}(s_i)\\
&+\frac{M_{3,i}}{6}f_{sss}(s_i)
+R_{\ge4,i}.
\end{aligned}
\label{eq:supp_taylor_expansion}
\end{equation}
For a field with bounded fourth derivative,
$R_{\ge4,i}$ is the higher-order Taylor remainder,
with
\[
|R_{\ge4,i}|\le
\frac{\|f_{ssss}\|_\infty}{24}
\sum_j |w_{ij}|\,|\delta_{ij}|^4.
\]
Thus, $M_{1,i}\approx1$ and $M_{2,i}\approx0$ are
the leading consistency conditions; the third moment
and higher-order terms govern residual errors on
nonlinear fields.

We also report the dimensionless matrix-norm measure
\begin{equation}
\Gamma_k=h^k\|L_G^k\|_\infty,
\qquad h=\ell_G/N,\quad k\in\{1,2,3\},
\label{eq:supp_amplification}
\end{equation}
where $\|\cdot\|_\infty$ denotes the induced maximum
absolute row-sum norm. Analytical invariant arc length
is used to define test fields, compute reference
derivatives, and evaluate diagnostics, but never to
construct the learned coefficients.
\begin{table*}[t]
\centering
\caption{Stencil moments and dimensionless matrix-norm amplification of the learned operators on held-out curves. Entries are medians over 180 trials (three nonuniform samplings of each of 60 curves). For moment statistics, the median across stencil rows is first computed within each trial; matrix norms are evaluated on the full operator. Moments use locally unwrapped invariant arc-length offsets, with $h=\ell_G/N$.}
\label{tab:supp_stencil_moments}
\begingroup
\scriptsize
\setlength{\tabcolsep}{4pt}
\renewcommand{\arraystretch}{1.12}
\begin{tabular*}{\textwidth}{
@{}ll@{\extracolsep{\fill}}rrrrrrr@{}
}
\toprule
$G$ & $N$
& $|M_1-1|$ & $|M_2|/h$ & $|M_3|/h^2$
& $A_3/h^2$ & $\Gamma_1$ & $\Gamma_2$ & $\Gamma_3$\\
\midrule
E & 128  & $4.8\cdot10^{-4}$ & .0035 & 1.24 & 6.9 & .99 & .91 & .73\\
  & 256  & $1.5\cdot10^{-4}$ & .0028 & 1.59 & 8.7 & .98 & .85 & .67\\
  & 526  & $4.9\cdot10^{-5}$ & .0015 & 2.12 & 8.9 & .94 & .78 & .59\\
  & 1024 & $1.9\cdot10^{-5}$ & .0012 & 3.12 & 7.8 & .88 & .66 & .45\\
  & 2048 & $7.8\cdot10^{-6}$ & .0015 & 5.15 & 8.4 & .80 & .52 & .31\\
\midrule
S & 128  & $1.3\cdot10^{-3}$ & .0239 & 1.16 & 7.0 & 1.23 & 1.38 & 1.29\\
  & 256  & $3.8\cdot10^{-4}$ & .0150 & 1.52 & 8.4 & 1.21 & 1.30 & 1.26\\
  & 526  & $1.2\cdot10^{-4}$ & .0096 & 2.05 & 8.6 & 1.17 & 1.20 & 1.13\\
  & 1024 & $4.7\cdot10^{-5}$ & .0072 & 3.04 & 7.5 & 1.10 & 1.04 & .91\\
  & 2048 & $1.9\cdot10^{-5}$ & .0060 & 4.94 & 8.1 & 1.00 & .82 & .62\\
\midrule
EA & 128  & $4.3\cdot10^{-4}$ & .0086 & 1.22 & 6.9 & 1.03 & .97 & .80\\
   & 256  & $1.4\cdot10^{-4}$ & .0055 & 1.58 & 8.7 & 1.01 & .92 & .75\\
   & 526  & $4.5\cdot10^{-5}$ & .0035 & 2.11 & 8.9 & .98 & .85 & .67\\
   & 1024 & $1.7\cdot10^{-5}$ & .0027 & 3.11 & 7.8 & .91 & .72 & .52\\
   & 2048 & $7.1\cdot10^{-6}$ & .0023 & 5.10 & 8.4 & .83 & .57 & .35\\
\bottomrule
\end{tabular*}
\endgroup
\end{table*}
Table~\ref{tab:supp_stencil_moments} shows small
first- and second-moment defects across all three
geometries. The third-moment magnitudes are nonzero, and
their normalized values vary with sampling resolution.
Because polynomial reproduction is not imposed in
training, these are empirical stencil properties,
not a formal consistency or convergence guarantee.

\paragraph{Comparison with classical stencils.}
Table~\ref{tab:supp_classical_stencil_moments} gives
corresponding diagnostics for the classical first-order
stencils at $N=526$. Their smaller signed third moments
reflect stronger cancellation and polynomial reproduction
in the respective fitting coordinates. In particular,
classical stencils for similarity and equi-affine geometry
are constructed without access to the analytical invariant
arc-length parameter, so exact invariant-coordinate moment
conditions are not imposed. The absolute moment $A_3$
and $\Gamma_k$ additionally characterize coefficient
magnitudes and matrix-norm amplification; small signed
moments alone do not imply low amplification.
\begin{table*}[t]
\centering
\caption{Classical stencil moments and amplification at $N=526$. FD7 uses seven-point interpolation and Poly4-$W$ uses degree-four fitting on $W$ samples, as described in Section~\ref{sec:supp_baselines}. Stencils are constructed from the observations, while analytical invariant arc-length offsets are used only for the moment diagnostics.}
\label{tab:supp_classical_stencil_moments}
\begingroup
\scriptsize
\setlength{\tabcolsep}{4pt}
\renewcommand{\arraystretch}{1.12}
\begin{tabular*}{\textwidth}{
@{}ll@{\extracolsep{\fill}}rrrrrr@{}
}
\toprule
$G$ & Method
& $|M_2|/h$ & $|M_3|/h^2$
& $A_3/h^2$ & $\Gamma_1$ & $\Gamma_2$ & $\Gamma_3$\\
\midrule
E & FD7      & $4.8\cdot10^{-13}$ & $6.0\cdot10^{-12}$ & 4.8 & 2.29 & 5.09 & 9.83\\
  & Poly4-7  & $2.1\cdot10^{-10}$ & $2.5\cdot10^{-8}$ & 9.4 & 1.46 & 1.59 & 1.65\\
  & Poly4-15 & $6.0\cdot10^{-9}$ & $6.9\cdot10^{-7}$ & 53.0 & .66 & .29 & .14\\
  & Poly4-25 & $4.7\cdot10^{-8}$ & $5.5\cdot10^{-6}$ & 145.6 & .39 & .10 & .03\\
\midrule
S & FD7      & $3.2\cdot10^{-9}$ & $5.1\cdot10^{-7}$ & 4.6 & 2.83 & 7.70 & 18.34\\
  & Poly4-7  & $1.9\cdot10^{-5}$ & $2.2\cdot10^{-3}$ & 9.1 & 1.80 & 2.39 & 3.07\\
  & Poly4-15 & $5.2\cdot10^{-4}$ & .063 & 51.3 & .82 & .44 & .25\\
  & Poly4-25 & $4.1\cdot10^{-3}$ & .50 & 142.9 & .48 & .15 & .05\\
\midrule
EA & FD7      & $1.0\cdot10^{-9}$ & $1.6\cdot10^{-7}$ & 4.8 & 2.38 & 5.49 & 11.02\\
   & Poly4-7  & $6.4\cdot10^{-6}$ & $7.2\cdot10^{-4}$ & 9.4 & 1.52 & 1.71 & 1.85\\
   & Poly4-15 & $1.8\cdot10^{-4}$ & .020 & 52.9 & .69 & .32 & .15\\
   & Poly4-25 & $1.4\cdot10^{-3}$ & .16 & 145.9 & .41 & .11 & .03\\
\bottomrule
\end{tabular*}
\endgroup
\end{table*}
\paragraph{Taylor-error decomposition.}
To explain the first-order differentiation error on the
oscillatory fields $f_m$, $m\in\{4,8\}$, define
\begin{equation}
\begin{aligned}
T_{1,i}&=(M_{1,i}-1)f_s(s_i),\\
T_{2,i}&=\frac{M_{2,i}}{2}f_{ss}(s_i),\\
T_{3,i}&=\frac{M_{3,i}}{6}f_{sss}(s_i).
\end{aligned}
\label{eq:supp_taylor_terms}
\end{equation}
With $e_i=(L_Gf)_i-f_s(s_i)$, we evaluate the residual
$R_{\ge4}=e-T_1-T_2-T_3$, giving an exact additive
decomposition of the measured error. The reported
component magnitudes are $\|T_r\|_2/\|e\|_2$ and
$\|R_{\ge4}\|_2/\|e\|_2$, aggregated across trials.
These ratios need not sum to one because the error
components are not orthogonal.
\begin{table*}[t]
\centering
\caption{First-order Taylor-error decomposition for two unseen intrinsic oscillatory fields. For each frequency, $E_1$ is NRMSE (\%), and $T_1$, $T_2$, $T_3$, and $R_{\ge4}$ are the median ratios of their $\ell_2$ norms to the total error norm. The classical rows use $N=526$. Values shown as $0.00$ are rounded, not necessarily identically zero.}
\label{tab:supp_taylor_decomposition}
\begingroup
\scriptsize
\setlength{\tabcolsep}{2pt}
\renewcommand{\arraystretch}{1.12}
\begin{tabular*}{\textwidth}{
@{}ll@{\extracolsep{\fill}}rrrrrrrrrr@{}
}
\toprule
& & \multicolumn{5}{c}{$m=8$}
    & \multicolumn{5}{c}{$m=4$}\\
\cmidrule(lr){3-7}\cmidrule(lr){8-12}
$G$ & $N$ / Method
& $E_1$ & $T_1$ & $T_2$ & $T_3$ & $R_{\ge4}$
& $E_1$ & $T_1$ & $T_2$ & $T_3$ & $R_{\ge4}$\\
\midrule
E & 128 & 3.9 & .01 & .02 & .85 & .18
        & .83 & .07 & .05 & 1.01 & .06\\
  & 256 & 1.1 & .02 & .03 & 1.00 & .02
        & .25 & .07 & .06 & 1.06 & .01\\
  & 526 & .33 & .02 & .02 & 1.02 & .00
        & .078 & .07 & .05 & 1.07 & .00\\
  & 1024 & .13 & .02 & .02 & 1.02 & .00
         & .030 & .07 & .05 & 1.07 & .00\\
  & 2048 & .052 & .02 & .04 & 1.02 & .00
         & .012 & .07 & .07 & 1.07 & .00\\
\midrule
S & 128 & 4.6 & .05 & .14 & .79 & .19
        & 1.1 & .21 & .31 & .85 & .07\\
  & 256 & 1.2 & .05 & .17 & .96 & .02
        & .32 & .20 & .33 & .92 & .01\\
  & 526 & .37 & .05 & .17 & .98 & .00
        & .10 & .20 & .33 & .92 & .00\\
  & 1024 & .14 & .05 & .17 & .98 & .00
         & .038 & .20 & .33 & .92 & .00\\
  & 2048 & .059 & .05 & .18 & .98 & .00
         & .016 & .20 & .33 & .92 & .00\\
\midrule
EA & 128 & 4.0 & .01 & .06 & .84 & .18
         & .86 & .07 & .14 & .99 & .06\\
   & 256 & 1.1 & .02 & .07 & 1.00 & .02
         & .26 & .07 & .15 & 1.05 & .01\\
   & 526 & .33 & .02 & .07 & 1.01 & .00
         & .080 & .07 & .14 & 1.06 & .00\\
   & 1024 & .13 & .02 & .07 & 1.01 & .00
          & .031 & .07 & .14 & 1.06 & .00\\
   & 2048 & .052 & .02 & .07 & 1.01 & .00
          & .013 & .07 & .15 & 1.06 & .00\\
\midrule
\multicolumn{12}{@{}l}{\emph{Classical estimators, $N=526$}}\\
E & FD7
& $8.8\cdot10^{-7}$ & .00 & .00 & .00 & 1.00
& $1.4\cdot10^{-8}$ & .10 & .00 & .00 & .99\\
E & Poly4-15
& .061 & .00 & .00 & .00 & 1.00
& $.0038$ & .04 & .00 & .00 & 1.00\\
S & FD7
& $4.1\cdot10^{-6}$ & .00 & .02 & .08 & .95
& $2.4\cdot10^{-7}$ & .03 & .13 & .18 & .72\\
S & Poly4-15
& .11 & .00 & .05 & .19 & .91
& .012 & .03 & .24 & .44 & .65\\
EA & FD7
& $1.3\cdot10^{-6}$ & .00 & .02 & .06 & .98
& $5.8\cdot10^{-8}$ & .05 & .17 & .16 & .71\\
EA & Poly4-15
& .066 & .00 & .03 & .09 & .98
& $.0051$ & .03 & .17 & .29 & .86\\
\bottomrule
\end{tabular*}
\endgroup
\end{table*}
For the learned operators, the third-order term is
comparable in norm to the total first-order error for
both oscillatory frequencies when $N\ge256$, while
the higher-order remainder is small. Similarity geometry
also exhibits a more noticeable second-moment term.
The classical methods have much smaller total errors
on these clean curves; consequently, a larger
\emph{relative} higher-order remainder for a classical
stencil should not be confused with a larger absolute
remainder. These comparisons help explain the
accuracy--robustness trade-off without asserting a
particular asymptotic convergence order.

\begin{figure}[t]
    \centering
    \includegraphics[width=\columnwidth]
        {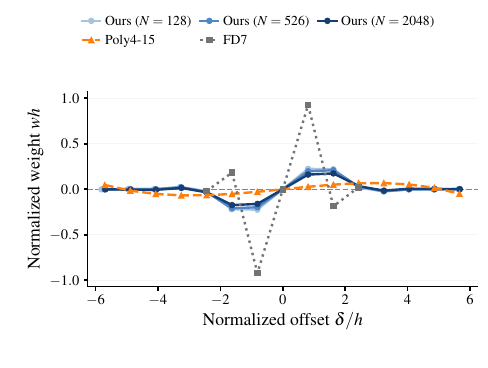}
    \caption{Representative Euclidean differentiation
    stencils. Learned weights at
    $N\in\{128,526,2048\}$ are compared with
    seven-point finite differences (FD7) and
    fourth-degree polynomial differentiation
    (Poly4-15) at $N=526$.
    The horizontal axis shows invariant arc-length
    offsets $\delta/h$, and the vertical axis
    shows normalized coefficients $wh$, where
    $h=\ell_G/N$.}
    \label{fig:supp_stencil_weights}
\end{figure}

\paragraph{Stencil weight distributions.}
Figure~\ref{fig:supp_stencil_weights} compares a
representative Euclidean learned stencil with FD7 and
Poly4-15. In this example, the learned operator places
relatively large same-signed coefficients at the first
two offsets on each side of the target, whereas FD7
has alternating coefficients and Poly4-15 distributes
its weights over a broader neighborhood. This
visualization illustrates one possible cancellation
pattern; the moment and amplification tables provide
the aggregate diagnostics.

\section{Additional Robustness to Coordinate Noise}
\label{sec:supp_noise}

\subsection{Euclidean and Similarity Geometries}
\label{sec:supp_noise_other_geometries}

We complement the equi-affine noise experiment in
Figure~6 of the main paper with Euclidean and similarity
results at $N=256$. Following Section~4.5 of the main paper,
independent Gaussian perturbations with standard deviation
$\sigma$ are added to the observed curve coordinates at
$\sigma/h\in\{0,0.001,0.01,0.03,0.1,0.2,0.3\}$,
where $h$ is the characteristic sample spacing used in that
experiment. Scalar-field values and analytical reference
derivatives are kept fixed. For each derivative order
$k\in\{1,2,3\}$, we report the median across held-out curves
of the geometric-mean NRMSE (\%) over the three unseen
scalar fields used in Section~4.5 of the main paper.
Baseline implementations are described in
Section~\ref{sec:supp_baselines}.

\begin{figure}[t]
    \centering
    \includegraphics[width=\columnwidth]
        {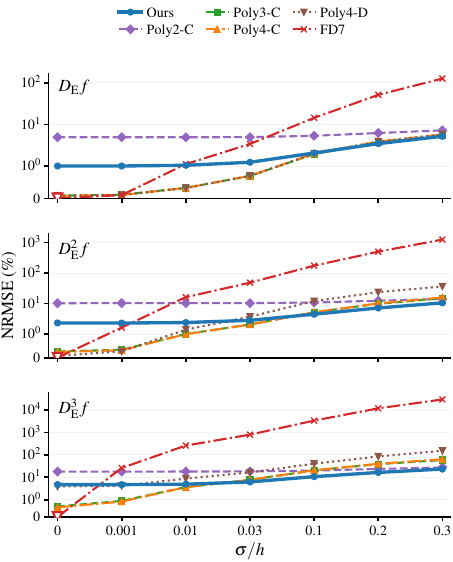}

\caption{Euclidean differentiation under coordinate
noise at $N=256$. Clean FD7 errors below $0.01\%$
are shown at this upper bound using open downward
markers.}

    \label{fig:supp_noise_euclidean}
\end{figure}

\begin{figure}[t]
    \centering
    \includegraphics[width=\columnwidth]
        {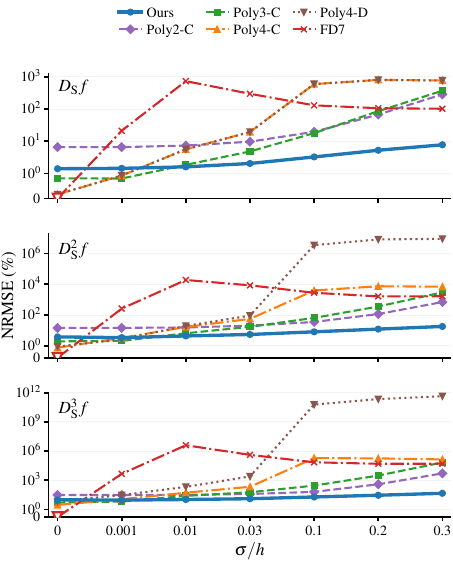}

\caption{Similarity-invariant differentiation under
coordinate noise at $N=256$. Clean FD7 errors
below $0.01\%$ are likewise shown as upper bounds.}

    \label{fig:supp_noise_similarity}
\end{figure}

Among the methods plotted in
Figure~\ref{fig:supp_noise_euclidean}, the learned operator
has the lowest error at the evaluated levels
$\sigma/h\ge 0.2$ for the first derivative,
$\sigma/h\ge 0.1$ for the second, and
$\sigma/h\ge 0.03$ for the third. At $\sigma/h=0.3$,
its errors are $5.21/10.6/23.3\%$ for orders one
through three, compared with $7.22/14.2/27.6\%$
for Poly2-C. Wider polynomial supports are examined below.

In similarity geometry
(Figure~\ref{fig:supp_noise_similarity}), the learned
operator has the lowest error among the plotted methods
at every evaluated level $\sigma/h\ge 0.01$ across all
three orders. At $\sigma/h=0.3$, its errors are
$7.79/18.3/46.6\%$, compared with $285/702/5193\%$
for Poly2-C. Some curvature-dependent classical
constructions exhibit severe numerical amplification
under coordinate noise; the clean-data advantage of
classical differentiation does not generally persist
in these noisy settings.

\subsection{Wider-Support Polynomial Comparisons}
\label{sec:supp_noise_wider_support}

To assess the effect of classical stencil width,
we additionally evaluate composed degree-four polynomial
estimators with $W\in\{15,25,35\}$. For each width, the
first-order stencil is constructed from the observed
coordinates and applied successively to obtain higher
orders (Poly4-$W$-C), as for the learned operator.
Table~\ref{tab:supp_noise_wider_support} reports the
results at three selected nonzero noise levels and on
clean observations. The polynomial degree is fixed,
and the window sizes are not separately optimized for
each noise condition.

\begin{table*}[t]
\centering
\caption{Robustness to coordinate noise with increased
classical polynomial support at $N=256$.
Entries report median geometric-mean NRMSE
(\%, lower is better) across three unseen scalar
fields. Poly4-$W$-C denotes a composed
fourth-degree polynomial estimator with first-order
window size $W$. Bold indicates the lowest
error within each geometry, derivative order,
and noise level.}
\label{tab:supp_noise_wider_support}
\begingroup
\scriptsize
\setlength{\tabcolsep}{5pt}
\renewcommand{\arraystretch}{1.12}

\begin{tabular*}{\textwidth}{
@{}lll@{\extracolsep{\fill}}rrrr@{}
}
\toprule
& & & \multicolumn{4}{c}{$\sigma/h$}\\
\cmidrule(lr){4-7}
Geometry & Order & Method
& $0$ & $0.03$ & $0.1$ & $0.3$\\
\midrule

\multirow{12}{*}{Euclidean}
& \multirow{4}{*}{$D^1$}
& Ours       & 1.01 & 1.24 & 2.07 & 5.21\\
& & Poly4-15-C & \textbf{0.09} & \textbf{0.70} & \textbf{2.00} & 5.74\\
& & Poly4-25-C & 0.65 & 1.10 & 2.06 & \textbf{4.63}\\
& & Poly4-35-C & 2.22 & 2.44 & 3.34 & 5.91\\
\cmidrule(lr){2-7}

& \multirow{4}{*}{$D^2$}
& Ours       & 2.33 & 2.84 & 4.50 & 10.6\\
& & Poly4-15-C & \textbf{0.25} & \textbf{2.05} & 5.23 & 15.9\\
& & Poly4-25-C & 1.80 & 2.46 & \textbf{4.19} & \textbf{8.68}\\
& & Poly4-35-C & 5.67 & 5.83 & 6.65 & 10.3\\
\cmidrule(lr){2-7}

& \multirow{4}{*}{$D^3$}
& Ours       & 4.72 & 6.20 & 10.7 & 23.3\\
& & Poly4-15-C & \textbf{0.56} & 7.71 & 20.6 & 63.6\\
& & Poly4-25-C & 3.91 & \textbf{5.46} & \textbf{10.2} & 21.5\\
& & Poly4-35-C & 11.7 & 11.8 & 12.8 & \textbf{20.0}\\

\midrule

\multirow{12}{*}{Similarity}
& \multirow{4}{*}{$D^1$}
& Ours       & 1.41 & \textbf{2.05} & \textbf{3.27} & \textbf{7.79}\\
& & Poly4-15-C & \textbf{0.17} & 19.4 & 593 & 767\\
& & Poly4-25-C & 1.18 & 6.36 & 17.2 & 353\\
& & Poly4-35-C & 3.67 & 6.98 & 11.9 & 26.6\\
\cmidrule(lr){2-7}

& \multirow{4}{*}{$D^2$}
& Ours       & 3.84 & \textbf{5.51} & \textbf{8.19} & \textbf{18.3}\\
& & Poly4-15-C & \textbf{0.85} & 56.8 & 3964 & 6943\\
& & Poly4-25-C & 4.77 & 14.8 & 34.1 & 940\\
& & Poly4-35-C & 12.0 & 14.2 & 22.7 & 41.8\\
\cmidrule(lr){2-7}

& \multirow{4}{*}{$D^3$}
& Ours       & 10.0 & \textbf{12.9} & \textbf{19.5} & \textbf{46.6}\\
& & Poly4-15-C & \textbf{2.94} & 217 & $1.9\cdot10^5$ & $1.4\cdot10^5$\\
& & Poly4-25-C & 14.0 & 35.8 & 75.0 & $1.4\cdot10^4$\\
& & Poly4-35-C & 29.5 & 30.6 & 43.1 & 79.6\\

\midrule

\multirow{12}{*}{Equi-affine}
& \multirow{4}{*}{$D^1$}
& Ours       & 1.05 & \textbf{1.36} & \textbf{2.33} & \textbf{5.88}\\
& & Poly4-15-C & \textbf{0.10} & 5.84 & 37.6 & 51.9\\
& & Poly4-25-C & 0.72 & 2.62 & 6.21 & 30.5\\
& & Poly4-35-C & 2.41 & 3.44 & 5.44 & 11.0\\
\cmidrule(lr){2-7}

& \multirow{4}{*}{$D^2$}
& Ours       & 2.35 & \textbf{3.23} & \textbf{5.33} & \textbf{13.1}\\
& & Poly4-15-C & \textbf{0.30} & 17.0 & 105 & 127\\
& & Poly4-25-C & 1.94 & 6.06 & 13.1 & 49.4\\
& & Poly4-35-C & 5.60 & 7.12 & 10.7 & 18.1\\
\cmidrule(lr){2-7}

& \multirow{4}{*}{$D^3$}
& Ours       & 5.34 & \textbf{7.44} & \textbf{13.2} & \textbf{30.3}\\
& & Poly4-15-C & \textbf{1.08} & 65.4 & 609 & 598\\
& & Poly4-25-C & 5.60 & 15.7 & 31.6 & 150\\
& & Poly4-35-C & 13.2 & 14.5 & 21.5 & 36.3\\

\bottomrule
\end{tabular*}
\endgroup
\end{table*}

The wider polynomial stencils improve noise robustness
at the expense of clean-data accuracy. In Euclidean
geometry, Poly4-25-C and Poly4-35-C can match or
outperform the learned operator. For example, at
$\sigma/h=0.3$, Poly4-35-C achieves a third-order
error of $20.0\%$, versus $23.3\%$ for Ours.

At the three nonzero noise levels tabulated
($\sigma/h\in\{0.03,0.1,0.3\}$), Ours has lower
errors than all three polynomial support choices
in similarity and equi-affine geometry, across
all derivative orders. At $\sigma/h=0.3$, the
third-order errors are $46.6\%$ versus $79.6\%$
for the strongest polynomial configuration in
similarity geometry, and $30.3\%$ versus $36.3\%$
in equi-affine geometry.

Thus, increasing polynomial support can substantially
improve classical noise stability, but does not remove
the learned operator's advantage in the reported
similarity and equi-affine conditions. These are
relative improvements; absolute errors at high noise
can still be substantial.

\section{Additional MPEG-7 Matching and Completion Results}
\label{sec:supp_mpeg7}

We provide additional results for the reference-assisted partial-contour
matching and completion experiment in Section~4.6 of the main paper.
Each visibility and noise condition contains 140 queries, evaluated
against the same gallery of all 1,400 MPEG-7 contours, including each
query's source. The visible-boundary fractions are 60\%, 70\%, 80\%,
and 90\%. In the noisy conditions, independent Gaussian coordinate
perturbations have standard deviation $\sigma=0.5h$ per coordinate,
where $h$ is the mean spacing along the visible query arc.

The learned operator is pretrained on unrelated
curves and remains frozen throughout this
evaluation. No fragment-specific model training
or fine-tuning is performed. 

\subsection{Extended Retrieval and Completion Results}
\label{sec:supp_mpeg7_extended}

Tables~\ref{tab:completion_success_all}--\ref{tab:completion_iou_all}
report the complete Success@5\%, exact-source Top-1 retrieval, and
silhouette IoU comparisons, including additional classical estimators.
Deep Signatures leads completion success at three of four clean
visibility levels and IoU at all four; Ours leads Success@5\%, Top-1,
and IoU at every noisy visibility level. At 60\% clean visibility,
Ours ties P2-C for the highest Top-1 score.

FD7 exhibits substantially lower source
re-identification and completion success on these
rasterized contours. Its similarly low Top-1 scores
suggest that the difficulty arises already during
signature matching. This behavior is consistent
with the sensitivity of short-support numerical
differentiation to contour discretization and
successive derivative estimation.

\begin{table*}[t]
\centering
\caption{Extended MPEG-7 completion Success@5\% (percentage of queries). Entries are scores on the same 140 queries per visibility and condition, comparing Ours, Deep Signatures (Deep Sig.), and classical estimators; higher is better. Best value(s) in each row are bold.}
\label{tab:completion_success_all}
\begingroup
\scriptsize
\setlength{\tabcolsep}{3.6pt}
\renewcommand{\arraystretch}{1.12}
\begin{tabular*}{\textwidth}{@{}ll@{\extracolsep{\fill}}rrrrrrrr@{}}
\toprule
Cond. & Vis. & Ours & Deep Sig. & P4-25 & P2-C & P3-C & P4-C & P4-D & FD7 \\
\midrule
\multirow{4}{*}{Clean} & 90\% & 93.6 & \textbf{96.4} & 84.3 & 87.9 & 70.7 & 67.1 & 55.7 & 7.1 \\
 & 80\% & 90.7 & \textbf{97.9} & 83.6 & 84.3 & 72.1 & 70.0 & 55.0 & 7.1 \\
 & 70\% & 89.3 & \textbf{95.7} & 80.0 & 81.4 & 72.9 & 71.4 & 45.7 & 11.4 \\
 & 60\% & \textbf{87.1} & 85.0 & 80.7 & 85.0 & 74.3 & 70.7 & 45.0 & 15.7 \\
\midrule
\multirow{4}{*}{Noisy} & 90\% & \textbf{90.0} & 55.7 & 76.4 & 81.4 & 62.9 & 60.7 & 51.4 & 5.7 \\
 & 80\% & \textbf{89.3} & 52.9 & 72.9 & 80.7 & 60.7 & 60.7 & 50.7 & 5.7 \\
 & 70\% & \textbf{80.7} & 46.4 & 69.3 & 74.3 & 55.7 & 52.9 & 37.9 & 5.0 \\
 & 60\% & \textbf{80.7} & 32.9 & 75.0 & 75.0 & 60.7 & 60.0 & 42.1 & 12.1 \\
\bottomrule
\end{tabular*}
\endgroup
\end{table*}

\begin{table*}[t]
\centering
\caption{Exact-source re-identification on MPEG-7 (Top-1, \%). Each condition contains 140 queries and uses the same matching protocol as Table~\ref{tab:completion_success_all}. Higher is better; best value(s) in each row are bold.}
\label{tab:completion_top1_all}
\begingroup
\scriptsize
\setlength{\tabcolsep}{3.6pt}
\renewcommand{\arraystretch}{1.12}
\begin{tabular*}{\textwidth}{@{}ll@{\extracolsep{\fill}}rrrrrrrr@{}}
\toprule
Cond. & Vis. & Ours & Deep Sig. & P4-25 & P2-C & P3-C & P4-C & P4-D & FD7 \\
\midrule
\multirow{4}{*}{Clean} & 90\% & 89.3 & \textbf{90.0} & 82.9 & 85.0 & 68.6 & 65.0 & 50.7 & 7.9 \\
 & 80\% & 87.1 & \textbf{91.4} & 80.0 & 80.7 & 68.6 & 65.7 & 46.4 & 6.4 \\
 & 70\% & 82.1 & \textbf{85.0} & 76.4 & 76.4 & 70.0 & 66.4 & 34.3 & 10.7 \\
 & 60\% & \textbf{80.0} & 77.1 & 77.1 & \textbf{80.0} & 73.6 & 67.1 & 35.7 & 15.0 \\
\midrule
\multirow{4}{*}{Noisy} & 90\% & \textbf{82.1} & 43.6 & 72.9 & 76.4 & 57.9 & 56.4 & 37.1 & 5.7 \\
 & 80\% & \textbf{84.3} & 35.7 & 69.3 & 75.7 & 56.4 & 56.4 & 42.9 & 5.0 \\
 & 70\% & \textbf{79.3} & 29.3 & 66.4 & 73.6 & 55.0 & 48.6 & 27.9 & 4.3 \\
 & 60\% & \textbf{75.0} & 25.7 & 67.1 & 70.7 & 55.7 & 54.3 & 35.7 & 12.1 \\
\bottomrule
\end{tabular*}
\endgroup
\end{table*}

\begin{table*}[t]
\centering
\caption{Silhouette IoU of completed MPEG-7 shapes. Failed completions contribute zero IoU. Each condition contains 140 queries; higher is better. Best value(s) in each row are bold.}
\label{tab:completion_iou_all}
\begingroup
\scriptsize
\setlength{\tabcolsep}{3.6pt}
\renewcommand{\arraystretch}{1.12}
\begin{tabular*}{\textwidth}{@{}ll@{\extracolsep{\fill}}rrrrrrrr@{}}
\toprule
Cond. & Vis. & Ours & Deep Sig. & P4-25 & P2-C & P3-C & P4-C & P4-D & FD7 \\
\midrule
\multirow{4}{*}{Clean} & 90\% & .954 & \textbf{.964} & .919 & .945 & .824 & .817 & .833 & .354 \\
 & 80\% & .939 & \textbf{.967} & .909 & .920 & .833 & .835 & .802 & .363 \\
 & 70\% & .929 & \textbf{.950} & .904 & .916 & .854 & .835 & .760 & .369 \\
 & 60\% & .911 & \textbf{.929} & .882 & .920 & .883 & .847 & .734 & .401 \\
\midrule
\multirow{4}{*}{Noisy} & 90\% & \textbf{.945} & .844 & .870 & .900 & .798 & .762 & .789 & .375 \\
 & 80\% & \textbf{.938} & .801 & .858 & .900 & .777 & .778 & .771 & .330 \\
 & 70\% & \textbf{.911} & .777 & .861 & .871 & .779 & .748 & .725 & .314 \\
 & 60\% & \textbf{.891} & .713 & .866 & .881 & .778 & .788 & .726 & .398 \\
\bottomrule
\end{tabular*}
\endgroup
\end{table*}

\subsection{Paired Statistical Comparisons}
\label{sec:supp_mpeg7_paired}

Tables~\ref{tab:completion_ci_extra_succ}--
\ref{tab:completion_ci_extra_iou} report paired Ours-minus-baseline
differences for P2-C, P3-C, P4-C, and P4-D on the same queries.
The 95\% intervals are obtained from 5,000 paired bootstrap
resamples of the 140 query shapes within each condition.
Differences in Success@5\% and Top-1 are expressed in percentage
points; IoU differences are expressed on the unit interval.
Under coordinate noise, the gains over these polynomial baselines
are generally larger than in clean conditions. Several clean
comparisons against P2-C, especially for IoU, have intervals
that include zero, so the results do not imply uniform superiority
under clean observations.

\begin{table*}[t]
\centering
\caption{Paired Ours-minus-baseline differences in completion Success@5\% (percentage points), with 95\% intervals from 5,000 paired bootstrap resamples of the 140 queries per condition. Positive differences favor Ours.}
\label{tab:completion_ci_extra_succ}
\begingroup
\footnotesize
\setlength{\tabcolsep}{3pt}
\renewcommand{\arraystretch}{1.12}

\begin{tabular*}{\textwidth}{@{}ll@{\extracolsep{\fill}}cccc@{}}
\toprule
Cond. & Vis. & Ours $-$ P2-C & Ours $-$ P3-C & Ours $-$ P4-C & Ours $-$ P4-D \\
\midrule
\multirow{4}{*}{Clean} & 90\% & $+5.7 [+1.4, +10.7]$ & $+22.9 [+15.7, +30.0]$ & $+26.4 [+19.3, +33.6]$ & $+37.9 [+29.3, +46.4]$ \\
 & 80\% & $+6.4 [+1.4, +11.4]$ & $+18.6 [+12.1, +25.7]$ & $+20.7 [+14.3, +27.9]$ & $+35.7 [+26.4, +45.0]$ \\
 & 70\% & $+7.9 [+2.1, +13.6]$ & $+16.4 [+10.0, +23.6]$ & $+17.9 [+11.4, +25.0]$ & $+43.6 [+35.0, +52.1]$ \\
 & 60\% & $+2.1 [-2.9, +7.9]$ & $+12.9 [+6.4, +19.3]$ & $+16.4 [+10.0, +23.6]$ & $+42.1 [+32.9, +51.4]$ \\
\midrule
\multirow{4}{*}{Noisy} & 90\% & $+8.6 [+2.9, +14.3]$ & $+27.1 [+20.0, +35.0]$ & $+29.3 [+21.4, +37.1]$ & $+38.6 [+29.3, +47.9]$ \\
 & 80\% & $+8.6 [+2.9, +14.3]$ & $+28.6 [+20.7, +36.4]$ & $+28.6 [+21.4, +36.4]$ & $+38.6 [+30.0, +47.9]$ \\
 & 70\% & $+6.4 [+0.0, +13.6]$ & $+25.0 [+17.9, +32.9]$ & $+27.9 [+20.0, +35.7]$ & $+42.9 [+34.3, +52.1]$ \\
 & 60\% & $+5.7 [-0.7, +12.1]$ & $+20.0 [+13.6, +27.1]$ & $+20.7 [+13.6, +28.6]$ & $+38.6 [+29.3, +48.6]$ \\
\bottomrule
\end{tabular*}
\endgroup
\end{table*}

\begin{table*}[t]
\centering
\caption{Paired Ours-minus-baseline differences in exact-source Top-1 retrieval (percentage points), with 95\% paired-query bootstrap intervals (5,000 resamples). Positive differences favor Ours.}
\label{tab:completion_ci_extra_top1}
\begingroup
\footnotesize
\setlength{\tabcolsep}{3pt}
\renewcommand{\arraystretch}{1.12}

\begin{tabular*}{\textwidth}{@{}ll@{\extracolsep{\fill}}cccc@{}}
\toprule
Cond. & Vis. & Ours $-$ P2-C & Ours $-$ P3-C & Ours $-$ P4-C & Ours $-$ P4-D \\
\midrule
\multirow{4}{*}{Clean} & 90\% & $+4.3 [-1.4, +10.0]$ & $+20.7 [+13.6, +28.6]$ & $+24.3 [+17.1, +32.1]$ & $+38.6 [+30.0, +47.1]$ \\
 & 80\% & $+6.4 [+0.7, +12.1]$ & $+18.6 [+11.4, +25.7]$ & $+21.4 [+14.3, +29.3]$ & $+40.7 [+30.7, +50.0]$ \\
 & 70\% & $+5.7 [-1.4, +12.9]$ & $+12.1 [+5.0, +19.3]$ & $+15.7 [+7.9, +23.6]$ & $+47.9 [+38.6, +57.1]$ \\
 & 60\% & $+0.0 [-6.4, +7.1]$ & $+6.4 [-0.7, +14.3]$ & $+12.9 [+5.0, +20.7]$ & $+44.3 [+34.3, +54.3]$ \\
\midrule
\multirow{4}{*}{Noisy} & 90\% & $+5.7 [-0.7, +12.1]$ & $+24.3 [+15.7, +32.1]$ & $+25.7 [+17.1, +34.3]$ & $+45.0 [+35.7, +53.6]$ \\
 & 80\% & $+8.6 [+2.1, +15.0]$ & $+27.9 [+19.3, +36.4]$ & $+27.9 [+20.0, +36.4]$ & $+41.4 [+32.1, +50.7]$ \\
 & 70\% & $+5.7 [-0.7, +12.1]$ & $+24.3 [+16.4, +32.1]$ & $+30.7 [+22.9, +39.3]$ & $+51.4 [+42.9, +60.0]$ \\
 & 60\% & $+4.3 [-2.1, +10.7]$ & $+19.3 [+12.1, +27.1]$ & $+20.7 [+13.6, +28.6]$ & $+39.3 [+30.0, +48.6]$ \\
\bottomrule
\end{tabular*}
\endgroup
\end{table*}

\begin{table*}[t]
\centering
\caption{Paired Ours-minus-baseline differences in silhouette IoU, with 95\% paired-query bootstrap intervals (5,000 resamples). Positive differences favor Ours.}
\label{tab:completion_ci_extra_iou}
\begingroup
\footnotesize
\setlength{\tabcolsep}{3pt}
\renewcommand{\arraystretch}{1.12}

\begin{tabular*}{\textwidth}{@{}ll@{\extracolsep{\fill}}cccc@{}}
\toprule
Cond. & Vis. & Ours $-$ P2-C & Ours $-$ P3-C & Ours $-$ P4-C & Ours $-$ P4-D \\
\midrule
\multirow{4}{*}{Clean} & 90\% & $+.009 [-.010, +.026]$ & $+.129 [+.086, +.176]$ & $+.137 [+.097, +.178]$ & $+.121 [+.083, +.158]$ \\
 & 80\% & $+.019 [-.005, +.045]$ & $+.106 [+.070, +.146]$ & $+.104 [+.069, +.142]$ & $+.137 [+.092, +.181]$ \\
 & 70\% & $+.012 [-.014, +.039]$ & $+.074 [+.040, +.111]$ & $+.094 [+.054, +.134]$ & $+.168 [+.123, +.214]$ \\
 & 60\% & $-.009 [-.040, +.019]$ & $+.027 [-.001, +.056]$ & $+.064 [+.034, +.097]$ & $+.176 [+.123, +.230]$ \\
\midrule
\multirow{4}{*}{Noisy} & 90\% & $+.044 [+.019, +.071]$ & $+.147 [+.105, +.192]$ & $+.183 [+.134, +.235]$ & $+.156 [+.115, +.196]$ \\
 & 80\% & $+.037 [+.011, +.067]$ & $+.160 [+.116, +.207]$ & $+.160 [+.116, +.206]$ & $+.166 [+.121, +.212]$ \\
 & 70\% & $+.040 [+.008, +.074]$ & $+.132 [+.088, +.178]$ & $+.163 [+.120, +.208]$ & $+.186 [+.141, +.233]$ \\
 & 60\% & $+.010 [-.027, +.047]$ & $+.113 [+.073, +.157]$ & $+.103 [+.068, +.140]$ & $+.165 [+.114, +.217]$ \\
\bottomrule
\end{tabular*}
\endgroup
\end{table*}

\subsection{Stagewise Analysis of Retrieval, Registration, and Completion}
\label{sec:supp_mpeg7_stages}

We distinguish three outcomes of the matching pipeline.
\emph{Top-1} records whether the exact source contour is retrieved.
\emph{Oracle-reference registration} measures alignment when the
correct source contour is supplied but correspondences and the
transformation must still be estimated. \emph{Completion Success@5\%}
measures the reconstructed missing arc using the reference retrieved
by the method. Table~\ref{tab:completion_stagewise} reports these
outcomes for the four principal methods.

To evaluate oracle-reference registration, let $p_i$,
$i=1,\ldots,N$, denote $N=2048$ samples of the true source
contour. Let $g^\star$ be the ground-truth transformation and
$\widehat g$ the estimated transformation, both mapping the
source into the query frame. Setting $q_i^\star=g^\star(p_i)$
and $\widehat q_i=\widehat g(p_i)$, we define
\begin{equation}
\label{eq:supp_mpeg7_registration_error}
e_{\mathrm{reg}} =
\frac{1}{r_{\mathrm{RMS}}}
\left(\frac{1}{N}\sum_{i=1}^{N}
\|\widehat q_i-q_i^\star\|_2^2\right)^{1/2},
\end{equation}
where $r_{\mathrm{RMS}}$ is the RMS radius of the true
transformed source contour,
\begin{equation}
\label{eq:supp_mpeg7_registration_radius}
r_{\mathrm{RMS}} =
\left(\frac{1}{N}\sum_{i=1}^{N}
\|q_i^\star-\overline q^\star\|_2^2\right)^{1/2},
\qquad
\overline q^\star=\frac{1}{N}\sum_{i=1}^{N}q_i^\star.
\end{equation}
Registration succeeds if $e_{\mathrm{reg}}<0.05$.
Ground-truth transforms are used only to score registration,
never to estimate the alignment. An unavailable signature or
failed transformation estimate would count as unsuccessful;
all methods returned valid registration estimates for all
queries in the reported conditions.

\begin{table*}[t]
\centering
\caption{Stagewise MPEG-7 evaluation for the four principal
methods (\%). Each entry lists \emph{Top-1 exact-source
retrieval / oracle-reference registration success / end-to-end
completion Success@5\%}.}
\label{tab:completion_stagewise}
\begingroup
\scriptsize
\setlength{\tabcolsep}{3pt}
\renewcommand{\arraystretch}{1.18}
\begin{tabular*}{\textwidth}{@{}ll@{\extracolsep{\fill}}cccc@{}}
\toprule
Cond. & Vis. & Ours & Deep Sig. & P2-C & P4-25 \\
\midrule
\multirow{4}{*}{Clean}
 & 90\% & 89.3 / 90.7 / 93.6 & \textbf{90.0 / 94.3 / 96.4} & 85.0 / 90.7 / 87.9 & 82.9 / 89.3 / 84.3 \\
 & 80\% & 87.1 / 87.9 / 90.7 & \textbf{91.4 / 92.1 / 97.9} & 80.7 / 85.7 / 84.3 & 80.0 / 87.1 / 83.6 \\
 & 70\% & 82.1 / 86.4 / 89.3 & \textbf{85.0 / 87.1 / 95.7} & 76.4 / 82.1 / 81.4 & 76.4 / 84.3 / 80.0 \\
 & 60\% & \textbf{80.0} / 81.4 / \textbf{87.1} & 77.1 / \textbf{88.6} / 85.0 & \textbf{80.0} / 86.4 / 85.0 & 77.1 / 81.4 / 80.7 \\
\midrule
\multirow{4}{*}{Noisy}
 & 90\% & \textbf{82.1 / 88.6 / 90.0} & 43.6 / 71.4 / 55.7 & 76.4 / 85.7 / 81.4 & 72.9 / 84.3 / 76.4 \\
 & 80\% & \textbf{84.3 / 90.0 / 89.3} & 35.7 / 75.7 / 52.9 & 75.7 / 85.0 / 80.7 & 69.3 / 82.1 / 72.9 \\
 & 70\% & \textbf{79.3 / 85.0 / 80.7} & 29.3 / 76.4 / 46.4 & 73.6 / 77.9 / 74.3 & 66.4 / 72.9 / 69.3 \\
 & 60\% & \textbf{75.0 / 79.3 / 80.7} & 25.7 / 70.0 / 32.9 & 70.7 / 75.0 / 75.0 & 67.1 / 72.9 / 75.0 \\
\bottomrule
\end{tabular*}
\endgroup
\end{table*}

On clean queries, Deep Signatures attains the highest
oracle-reference registration success at all visibility levels.
Among these four methods, Ours leads each of the three
metrics at every noisy visibility level. At 80\% noisy visibility,
for example, Ours obtains 84.3\% Top-1, 90.0\% oracle registration
success, and 89.3\% completion success, compared with
35.7\%, 75.7\%, and 52.9\% for Deep Signatures.

The three success rates are not nested: oracle-reference
registration excludes retrieval errors, whereas completion
uses the retrieved contour and can succeed even when that
contour is not the exact source. Furthermore, registration
and completion measure different geometric errors.

\section{Training Objective Ablations}
\label{sec:supp_training_ablations}

We examine the contributions of independent resampling,
contrastive negatives, and independent relocation to the
self-supervised objective of Section~3.3 of the main paper.
These ablations concern the training procedure; all
reported diagnostics are evaluated on held-out curves.

\subsection{Effect of Independent Resampling}
\label{sec:supp_sampling_ablation}

\paragraph{Motivation and training comparison.}
Equivariance alone does not determine differentiation
with respect to invariant arc length. For a regular
curve $\gamma(u)$ parameterized by $u$,
\begin{equation}
\frac{d\gamma}{du}
=
\frac{ds_G}{du}\frac{d\gamma}{ds_G}.
\label{eq:supp_sampling_chain}
\end{equation}
Both coordinate derivatives obey the prescribed
$G$-equivariance relation, but $d\gamma/du$ retains
the parameter-dependent speed $ds_G/du$.

The original training procedure uses independently
sampled anchor and positive neighborhoods around
corresponding targets on a curve and its transformed
copy. We compare it with a \emph{same-sampling}
ablation, in which the positive reuses the anchor's
sampled indices rather than an independently drawn
sampling pattern. The prescribed transformations,
relocations, negatives, model architecture, and
self-supervised loss are otherwise unchanged.
Separate models are trained for each geometry.

\paragraph{Controlled sampling-density evaluation.}
We evaluate both training variants on held-out
analytical curves at fixed geometric targets:
$72$ Fourier curves with eight targets each, giving
$576$ targets per geometry. At each target, five
local discretizations are constructed with relative
sample spacings
\begin{equation}
 r=\frac{h}{h_0}\in\{0.5,\,0.75,\,1,\,1.5,\,2\},
\end{equation}
where $h_0$ is the nominal spacing. The underlying
curve and target point do not change.

Let $v_G=D_G\gamma$ be the analytical invariant
arc-length derivative. We measure the signed
tangential gain of the predicted coordinate response
at each spacing,
\begin{equation}
 a_G(r)=
 \frac{\langle\widehat v_G(r),v_G\rangle}
 {\|v_G\|_2^2}.
\label{eq:supp_sampling_gain}
\end{equation}
To quantify its dependence on sampling density,
we fit, independently for each target,
\begin{equation}
 \log|a_G(r)|=\eta_G\log r+b.
\label{eq:supp_sampling_exponent}
\end{equation}
A value $\eta_G\approx0$ indicates nearly
sampling-independent response magnitude, whereas
$\eta_G\approx1$ is consistent with a response
proportional to local sample spacing, as in
sample-index differentiation. A fixed global
multiplicative calibration changes $b$ but not
$\eta_G$.

We additionally examine the first stencil moment
in invariant arc-length coordinates,
\begin{equation}
M_{1,G,i}=\sum_j w_{ij}\delta_{ij},
\label{eq:supp_sampling_moment}
\end{equation}
where $\delta_{ij}$ denotes the locally unwrapped
signed invariant arc-length offset defined in
Section~\ref{sec:supp_unseen_fields}.

For a first-derivative stencil in canonical scale,
$M_{1,G,i}$ should be close to one.

\begin{figure}[t]
\centering
\includegraphics[width=\columnwidth]{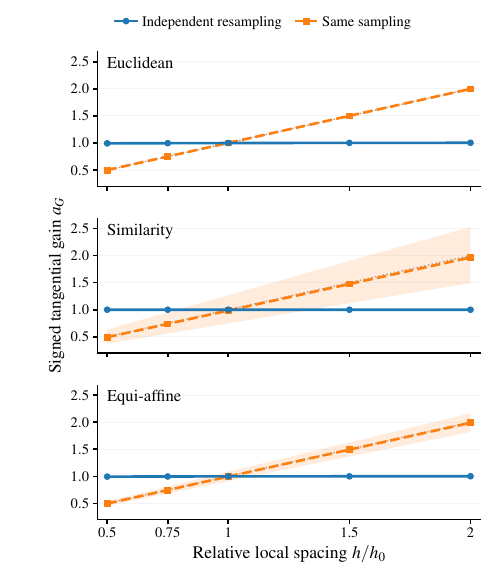}
\caption{Effect of independent resampling on signed
tangential gain under controlled local-spacing changes.
Curves show medians over $576$ fixed targets per
geometry; shading shows the 10th--90th percentiles.
The original models remain close to unit gain across
the tested fourfold spacing range, whereas the
same-sampling models vary approximately linearly
with spacing. Dotted reference lines indicate
unit gain and sample-index-like scaling.}
\label{fig:supp_sampling_ablation_gain}
\end{figure}

\begin{table}[t]
\centering
\caption{Sampling-density sensitivity and first-moment
consistency with and without independent resampling.
Exponents are median [p10, p90] over fixed targets;
first-moment errors are median [p90]. Lower
$|M_{1,G}-1|$ is better.}
\label{tab:supp_sampling_ablation}
\begingroup
\scriptsize
\setlength{\tabcolsep}{3pt}
\renewcommand{\arraystretch}{1.13}
\begin{tabular}{@{}llcc@{}}
\toprule
Geometry & Training & $\eta_G$ & $|M_{1,G}-1|$ \\
\midrule
\multirow{2}{*}{Euclidean}
 & Original & $0.008\,[0.007,0.008]$
            & $0.0031\,[0.0056]$ \\
 & Same sampling & $0.998\,[0.996,0.999]$
            & $0.4985\,[1.006]$ \\
\midrule
\multirow{2}{*}{Similarity}
 & Original & $0.000\,[-0.002,0.002]$
            & $0.000\,[0.001]$ \\
 & Same sampling & $0.998\,[0.996,0.999]$
            & $0.42\,[1.03]$ \\
\midrule
\multirow{2}{*}{Equi-affine}
 & Original & $0.005\,[0.004,0.006]$
            & $0.002\,[0.004]$ \\
 & Same sampling & $0.998\,[0.997,0.999]$
            & $0.46\,[0.99]$ \\
\bottomrule
\end{tabular}
\endgroup
\end{table}

Figure~\ref{fig:supp_sampling_ablation_gain} and
Table~\ref{tab:supp_sampling_ablation} show the
same distinction across all three geometries.
The original models have median density exponents
near zero and small first-moment defects. In
contrast, the same-sampling models have median
$\eta_G=0.998$ in all three geometries and much
larger first-moment errors, with gains increasing
from approximately $0.5$ to $2$ over the tested
spacing range.

The distinction is not a contradiction of
geometric equivariance: a sample-index-like
derivative may be equivariant while remaining
sensitive to discretization. These controlled
experiments therefore support independent
resampling as an important source of sampling
consistency during training. They do not establish
unique identification of the canonical derivative
from the self-supervised objective alone.

\subsection{Role of Contrastive Negatives}
\label{sec:supp_contrastive_ablation}

The positive equivariance loss alone admits a
collapsed solution. If the coefficient predictor
returns zero for every neighborhood, then
\begin{equation}
\widetilde v_a=\widetilde v_p=0
\quad\Longrightarrow\quad
\mathcal L_+=0.
\end{equation}
This satisfies the positive loss for every
transformation group without yielding a useful
operator. By contrast, the negative term in
Section~3.3 of the main paper assigns
$\mathcal L_-=\mu>0$ to this zero-response
solution. Contrastive negatives thus provide
non-collapse supervision; they do not, by
themselves, guarantee the canonical derivative
or remove its invariant scalar ambiguity.

\subsection{Role of Independent Relocation}
\label{sec:supp_relocation_ablation}

During training, each target-centered anchor,
positive, and negative neighborhood is independently
relocated. To assess this augmentation, we train
otherwise identical models with the relocation
vectors set to zero, while retaining independent
resampling and the remaining objective.

We evaluate two diagnostics on held-out neighborhoods:
the absolute sum $|\sum_jw_j|$ of predicted
coefficients and the relative sensitivity of the
\emph{raw coordinate response} to translations of
the input neighborhood. The latter concerns the
training-style response of Eq.~(12) in the main
paper, not the target-centered deployed action
of Eq.~(7).

\begin{table}[t]
\centering
\caption{Effect of independent relocation on raw
coefficient predictions. We report median and p90
of the absolute coefficient sum and median [p90]
of raw-response translation sensitivity (\%, lower
is better). These are not translation-invariance
errors of the deployed operator.}
\label{tab:supp_relocation_ablation}
\begingroup
\scriptsize
\setlength{\tabcolsep}{3pt}
\renewcommand{\arraystretch}{1.12}
\resizebox{\columnwidth}{!}{%
\begin{tabular}{@{}llccc@{}}
\toprule
Geometry & Training
& \multicolumn{2}{c}{$|\sum_jw_j|$}
& Translation (\%) \\
\cmidrule(lr){3-4}
& & Median & p90 & Median [p90] \\
\midrule
\multirow{2}{*}{Euclidean}
& Relocation
& $8.3\cdot10^{-6}$
& $1.2\cdot10^{-5}$
& $0.0011\,[0.0017]$ \\
& None
& $0.048$
& $0.062$
& $6.4\,[8.3]$ \\
\midrule
\multirow{2}{*}{Similarity}
& Relocation
& $5.4\cdot10^{-4}$
& $9.0\cdot10^{-4}$
& $0.019\,[0.050]$ \\
& None
& $19.7$
& $41.8$
& $39.7\,[90.1]$ \\
\midrule
\multirow{2}{*}{Equi-affine}
& Relocation
& $3.4\cdot10^{-5}$
& $5.1\cdot10^{-5}$
& $0.0094\,[0.022]$ \\
& None
& $0.24$
& $0.47$
& $7.9\,[15.6]$ \\
\bottomrule
\end{tabular}}
\endgroup
\end{table}

Table~\ref{tab:supp_relocation_ablation} shows
substantially smaller coefficient sums and raw
translation sensitivity with relocation in all
three geometries. These measurements suggest
that relocation discourages translation-dependent
raw response representations, with the largest
differences appearing in similarity geometry.

Importantly, the deployed operator predicts
coefficients from target-centered neighborhoods
and applies weighted differences relative to the
target. It is therefore exactly translation
invariant by construction, irrespective of the
raw coefficient sums or the use of relocation
during training. The ablation characterizes the
regularizing effect of the training augmentation,
not a requirement for translation invariance of
the final discrete operator.

\section{Transfer to Real-World Fragment Adjacency Retrieval}
\label{sec:supp_real_fragments}
Motivated by the jigsaw-puzzle example in
Figure~2 of the main paper, we further investigate
real-fragment adjacency retrieval.
\begin{figure*}[t]
    \centering
    \includegraphics[width=0.95\textwidth]
        {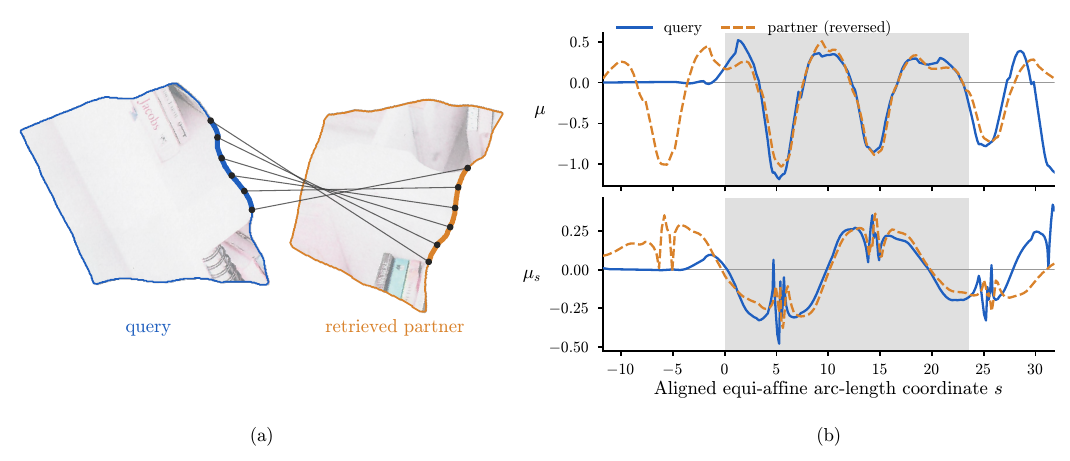}
    \caption{
    Differential-signature matching on real fragments.
    Left: matched boundary segments and estimated
    correspondences. Right: corresponding equi-affine
    curvature $\mu$ and derivative $\mu_s$ profiles,
    aligned over the matched arc-length interval.
    }
    \label{fig:supp_fragment_signature_match}
\end{figure*}

Reassembling fragmented objects is an important geometric
matching problem in cultural heritage preservation,
archaeological reconstruction, and document recovery.
Unlike conventional jigsaw puzzles, physical fragments
have irregular boundaries and unknown relative placements.
Identifying originally adjacent pieces, known as
\emph{pair searching}, is a fundamental step toward
reconstruction.

We evaluate the transfer of our learned differential
operators to this task using the real-fragment benchmark
of PairingNet~\cite{zhou2024pairingnet}, which combines
learned contour and image features. Recent tangent-angle
methods~\cite{brouillette2026} demonstrate strong
contour-only retrieval using training-free and learned
descriptors. Our objective is complementary: to assess
whether a pretrained, frozen differential operator
provides useful representations for fragment retrieval
without fragment-specific model training.

\subsection{Differential-Signature Matching}
\label{sec:supp_fragment_pipeline}

Each fragment is represented by its ordered boundary contour. We apply the frozen equi-affine operator to estimate the equi-affine curvature
$\mu=\widehat{\kappa}_{\mathrm{EA}}$ and its derivative $\mu_s$ with respect to equi-affine arc length, forming the differential signature
\begin{equation}
\Sigma(s) = \bigl(\mu(s),\mu_s(s)\bigr).
\label{eq:supp_fragment_signature}
\end{equation}

Local windows of the query signature are compared
with cyclic shifts of each candidate's boundary
signature. The resulting matching costs are used
to rank candidates, with rankings combined by
median-rank aggregation.
Figure~\ref{fig:supp_fragment_signature_match} illustrates
the resulting boundary correspondences and local signature agreement.
The resulting alignment proposals are verified through
rigid registration using correspondences induced by
equi-affine arc length. For each candidate, we retain
the registration with the longest contiguous run of
query boundary lying within $\tau=2.5$ pixels of the
candidate boundary. We define the contact $\mathcal C$
as the equi-affine arc length of this run.

The overlap $\mathcal O$ is the fraction of the
registered candidate boundary lying more than
$5$ pixels inside the query fragment.
Candidates are ranked by the compatibility score
\begin{equation}
S = \frac{\mathcal C}{10} - 10\,\mathcal O,
\label{eq:supp_fragment_pair_score}
\end{equation}
which rewards long boundary contact while penalizing interpenetration. The matching procedure uses contour geometry alone, without learned fragment-specific components.

We use the same pretrained equi-affine operator as
in the MPEG-7 experiments to evaluate its transfer
to real-fragment matching. Since rigid motions are
contained in the equi-affine group, the resulting
signatures are also invariant under the rigid
transformations considered during registration.

\subsection{Dataset and Evaluation}
\label{sec:supp_fragment_evaluation}

We use the real subset of the PairingNet benchmark,
comprising 320 manually cut and scanned fragments from
34 images, with 202 annotated adjacency pairs.
Following the directed pair-searching protocol,
each annotated source fragment is queried against
the other 319 fragments. Retrieval succeeds when
the annotated neighboring fragment appears among
the top-$k$ candidates.

For annotated pairs $\mathcal P$ and top-$k$ retrieved
set $\mathcal R_k(q)$, we report
\begin{equation}
\mathrm{Recall@}k =
\frac{1}{|\mathcal P|}
\sum_{(q,t)\in\mathcal P}
\mathbf{1}[t\in\mathcal R_k(q)],
\label{eq:supp_fragment_recall}
\end{equation}
for $k\in\{1,5,10,20\}$. 
All 202 annotated pairs are included in our
evaluation. Following the pair-searching protocol
of Brouillette et al.~\cite{brouillette2026},
the three identified unscoreable annotations
are counted as misses.

The learned operator is pretrained on unrelated
curves and remains frozen throughout this
evaluation. No fragment-specific model training
or fine-tuning is performed.

\subsection{Quantitative Results}
\label{sec:supp_fragment_results}

To isolate the effect of the differential estimator, we compare our learned operator with direct fourth-degree polynomial differentiation
(Poly4-D, $W=25$), keeping the signature-matching, registration, and candidate-ranking pipeline fixed.

\begin{figure*}[t]
    \centering
    \includegraphics[width=0.88\textwidth]
        {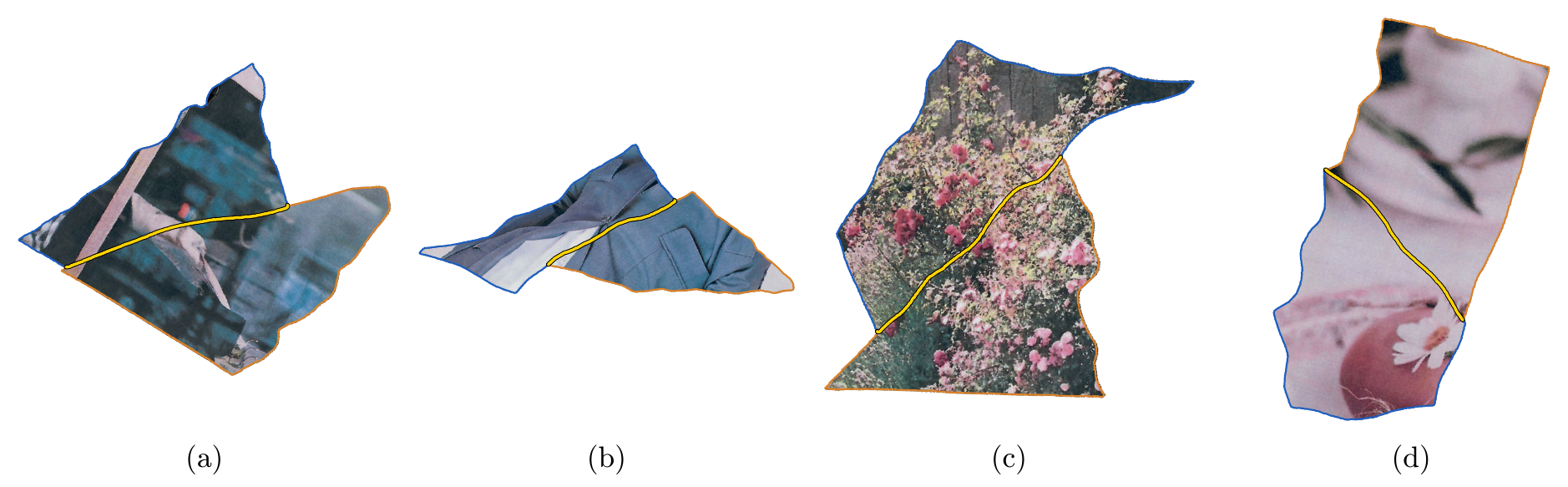}
    \caption{Selected successful real-fragment retrievals
    using our learned differential signatures.
    In all four examples, the correct neighboring fragment
    is ranked first. Blue and orange indicate fragment
    boundaries, while yellow highlights the verified
    contact regions under the estimated alignments.}
    \label{fig:supp_fragment_examples}
\end{figure*}

Table~\ref{tab:supp_fragment_retrieval} also includes
published fragment-retrieval results for context.

\begin{table}[H]
\centering
\caption{Real-fragment pair searching
(Recall@$k$, \%, higher is better).
Top: our evaluations on 202 annotated pairs;
bold identifies the best values within this block only.
Bottom: published results from~\cite{brouillette2026}.
$^\dagger$ denotes fragment-trained models;
dashes indicate unreported values.}
\label{tab:supp_fragment_retrieval}
\begingroup
\footnotesize
\setlength{\tabcolsep}{4pt}
\renewcommand{\arraystretch}{1.13}
\begin{tabular}{@{}lrrrr@{}}
\toprule
Method & R@1 & R@5 & R@10 & R@20 \\
\midrule
\multicolumn{5}{@{}l}{\emph{Our evaluations}} \\
\textbf{Ours} & \textbf{51.0} & \textbf{76.7}
   & \textbf{78.7} & \textbf{83.2} \\
Poly4 (same pipeline) & 43.6 & 64.9 & 65.3 & 67.8 \\
Tangent-angle (reimpl.) & 47.5 & 71.8 & 75.7 & 78.2 \\
\midrule
\multicolumn{5}{@{}l}{\emph{Previously reported results}} \\
Tangent-angle (training-free) & -- & 68.8 & 74.8 & -- \\
Tangent-angle (learned)$^\dagger$ & -- & 79.4 & 82.3 & -- \\
PairingNet$^\dagger$ & -- & 41.5 & 56.4 & -- \\
JigsawNet$^\dagger$ & -- & 23.7 & 32.6 & -- \\
\bottomrule
\end{tabular}
\endgroup
\end{table}

Replacing the learned operator with fourth-degree
polynomial differentiation (Poly4) reduces Recall@5
from 76.7\% to 64.9\%, a difference of 11.8
percentage points.
The learned representation also improves Recall@1, Recall@10, and Recall@20 by 7.4, 13.4, and 15.4 points, respectively. 
Within the evaluated matching pipeline, the
learned differential operator improves retrieval
performance over Poly4-25 across all reported
recall levels.

Our method also obtains competitive retrieval accuracy relative to specialized fragment-searching approaches. In particular, it achieves 76.7\% Recall@5, compared with 71.8\% for our training-free tangent-matcher reimplementation. The learned tangent-angle method of~\cite{brouillette2026} reports a higher Recall@5
of 79.4\%. These reference comparisons involve
different matching procedures and are not intended
to establish state-of-the-art performance.
Rather, the experiment demonstrates that geometric
differential operators pretrained without fragment
supervision can transfer effectively to a distinct
real-world retrieval task.

Figure~\ref{fig:supp_fragment_examples} illustrates
successful retrievals and their estimated alignments
on real fragments with diverse boundary geometries.

\end{document}